\documentclass[letterpaper]{article}
\PassOptionsToPackage{table}{xcolor}
\usepackage{aaai2027}

\usepackage[hyphens]{url}
\usepackage{graphicx}
\usepackage{natbib}
\usepackage{caption}
\usepackage{enumitem}
\usepackage{amsmath}
\usepackage{amssymb}
\usepackage{mathtools}
\usepackage{amsthm}
\usepackage{booktabs}
\usepackage{multirow}
\usepackage{textcomp}
\usepackage[capitalize,noabbrev]{cleveref}
\usepackage{placeins}
\usepackage{xcolor}    
\usepackage{float}
\usepackage{listings}
\usepackage{newfloat}
\usepackage{proof}
\usepackage{array}
\newcolumntype{L}[1]{>{\raggedright\arraybackslash}p{#1}}

\theoremstyle{plain}
\newtheorem{theorem}{Theorem}[section]
\newtheorem{proposition}[theorem]{Proposition}
\newtheorem{lemma}[theorem]{Lemma}

\theoremstyle{definition}

\theoremstyle{remark}

\title{\emph{GOAT}: Learning Geometry-Guided Mapping via Optimal Transport for Fast Adsorption Configuration Identification}
\author{
    Yipeng Su\textsuperscript{\rm 1}\equalcontrib,
    Yujie Yang\textsuperscript{\rm 2}\equalcontrib,
    Yujiao Yang\textsuperscript{\rm 1},
    Xiaojing Liu\textsuperscript{\rm 1},
    Shihua Huang\textsuperscript{\rm 3},
    Zhenzhong Wang\textsuperscript{\rm 1}\corresponding
}
\affiliations{
    \textsuperscript{\rm 1}School of Informatics, Xiamen University, Xiamen, Fujian, China\\
    \textsuperscript{\rm 2}Xiamen University Malaysia, Sepang, Selangor, Malaysia\\
    \textsuperscript{\rm 3}DexForce Co. Ltd., Shenzhen, Guangdong, China\\
    zhenzhongwang@xmu.edu.cn
}

\begin{document}

\maketitle

\begin{abstract}

Identifying the most stable configuration for a given adsorbate–catalyst system is crucial for catalyst design. Traditional methods rely on computationally expensive density functional theory computations. Although geometric deep learning has emerged as an efficient alternative, its high computational cost for processing complex 3D structures limits scalability in high-throughput screening.
This work proposes an optimal transport-based framework that learns a mapping from textual descriptors to geometric structures, enabling geometry-free inference at test time for high-throughput screening. Specifically, we formulate the mapping between textual descriptor distributions and geometry distributions as an optimal transport problem. We propose a refined optimal transport approach that operates at both the group level and the sample level, enabling high‑precision one‑to‑one mapping from textual descriptors to geometries. Once trained, our model predicts relaxed adsorption energies of configurations directly from textual descriptors alone, allowing rapid energy prediction across numerous candidate configurations and identifying the optimal one. On the initial structure-to-relaxed-energy task, the proposed method achieves comparable accuracy while being more than 12$\times$ faster than geometric models.

\end{abstract}


\section{Introduction}

The identification of the most stable adsorption configuration, i.e., the one with the global minimum adsorption energy, is fundamental for catalyst design~\cite{norskov2009solidcatalysts,norskov2011surfacechem}. For a given adsorbate–catalyst pair, numerous possible configurations exist, differing in adsorption site, molecular orientation, and local geometry~\cite{jung2023surfaceadsorbateopt}. Accurately determining the optimal configuration typically relies on exhaustive density functional theory (DFT) computations. However, the high computational cost remains prohibitive for large datasets and high-throughput screening~\cite{montoya2017adsorptionhighthroughput}, which has motivated the development of data-driven surrogates~\cite{liu2026agno,liu2026wdno,wang2026phyibmesh} for catalyst discovery~\cite{chen2025adsmt,chanussot-2021-open-catal,tran2023oc22,lan2023adsorbml,ock2023catberta,wang2024crystalline,wang2026taco}.

Existing catalyst-discovery methods fall into two broad categories. Geometric neural networks model adsorption systems as atomistic graphs using atomic coordinates and local geometric interactions~\cite{xie2018cgcnn,schutt2018schnet,gasteiger2020dimenetpp,gasteiger2022gemnetoc,equiformer_v2}; GAP and AdsMT further enhance prediction through graph-assisted pretraining or descriptor-augmented graph learning~\cite{ock2024multimodal,chen2025adsmt}.
Language-based methods instead encode adsorption systems as structured semantic sequences and predict relaxed adsorption energy directly from text~\cite{ock2023catberta,ock2024multimodal,zheng2025large,wang2026explainablemolecularpropertyprediction}. CatBERTa exemplifies this direction, showing that chemically meaningful descriptors can support accurate prediction without geometric input at inference time~\cite{ock2023catberta}.


Although a few recent works have attempted to bypass 3D geometries by using textual descriptors, they come at the cost of accuracy. Textual descriptor-based methods do not incorporate geometric knowledge, even though such geometric information is critical for energy prediction—simply ignoring geometry is clearly problematic~\cite{ock2023catberta}. While the graph‑assisted pretraining method GAP aligns geometric and textual descriptors via a CLIP‑style framework~\cite{ock2024multimodal,radford2021clip,jia2021align}, it only pulls paired text–geometry embeddings closer together, which falls short of establishing a precise one‑to‑one mapping from text to geometry. Consequently, there remains considerable room for improving prediction accuracy.


Adsorption energy is highly sensitive to local atomic arrangements~\cite{wang2026geomo}: slightly different text strings, e.g., ``top'' vs. ``bridge'' adsorption sites, can correspond to configurations with different energies. Therefore, to bypass 3D geometry for efficiency while preserving accuracy, the mapping must go beyond aligning overall distributions. Instead, an instance-level one-to-one correspondence is essential: each textual descriptor must map precisely and uniquely to its own geometry. 

To guarantee that each individual text descriptor maps uniquely to its exact geometric counterpart, we propose \emph{GOAT}, a \underline{G}eometry-guided mapping via \underline{O}ptimal tr\underline{a}nspor\underline{t} that operates at both the group level and the sample level. At the group level, it aligns the distribution of textual descriptors with that of geometric structures within each group. At the sample level, it establishes an exact one‑to‑one correspondence between individual text descriptors and their corresponding geometries. This strategy enables high‑precision mapping from text to geometry without requiring geometric input at test time. The contributions are summarized as follows: 1) We propose a new paradigm for adsorption configuration identification that requires only textual descriptors at inference time. This enables high efficiency at test time. 2) We introduce a group-conditioned optimal transport alignment that operates at both the group level and the sample level. This establishes a precise one-to-one correspondence between individual text descriptors and their exact geometric counterparts. 3) Extensive experiments on the OC20 IS2RE task demonstrate that our method achieves comparable or better accuracy than geometric models and runs over 12$\times$ faster than geometric models.

\section{Related Work}

\textbf{Structure-centric predictors.}
Structure-centric models predict relaxed adsorption energy from atomistic graphs using local coordination and geometry~\cite{gilmer2017neural,xie2018cgcnn,schutt2018schnet}.
DimeNet++~\cite{gasteiger2020dimenetpp}, DimeNet~\cite{klicpera2020dimenet}, GemNet~\cite{gasteiger2021gemnet}, and GemNet-OC~\cite{gasteiger2022gemnetoc} add angular and higher-order interactions; equivariant models, including EGNN~\cite{satorras2021egnn}, PaiNN~\cite{schutt2021equivariant}, eSCN~\cite{passaro2023reducing}, and EquiformerV2~\cite{equiformer_v2}, improve symmetry handling and OC20 accuracy~\cite{fuchs2020se3transformers,thoelke2022torchmdnet,batzner2022nequip,batatia2022mace,chen2022m3gnet,liu2022spherenet,wang2022comenet}.
Their need for explicit 3D geometries at inference limits screening efficiency.

\textbf{Descriptor-centric and multimodal predictors.}
Descriptor-centric methods instead encode adsorption systems as text or descriptors to reduce inference cost~\cite{ghanekar2022acegcn}.
SciBERT~\cite{beltagy2019scibert}, BioBERT~\cite{lee2020biobert}, MatSciBERT~\cite{gupta2022matscibert}, MOFormer~\cite{cao2023moformer}, and Molecular Transformer~\cite{schwaller2019moleculartransformer} demonstrate the value of textual pretraining, while CatBERTa~\cite{ock2023catberta} applies it to relaxed adsorption energy prediction.
Hybrid methods, including MolCLR~\cite{wang2022molclr}, MoleculeSTM~\cite{liu2023moleculestm}, GAP~\cite{ock2024multimodal}, and AdsMT~\cite{chen2025adsmt}, add geometric cues through graph-assisted pretraining or multimodal learning~\cite{wang2026mgaham}, improving text regression.
However, these methods do not enforce exact sample-wise descriptor-to-geometry correspondence, which is needed for geometry-free inference with geometric fidelity.

\section{Methodology}

\begin{figure*}[t!]
    \centering
   \includegraphics[width=1.0\textwidth]{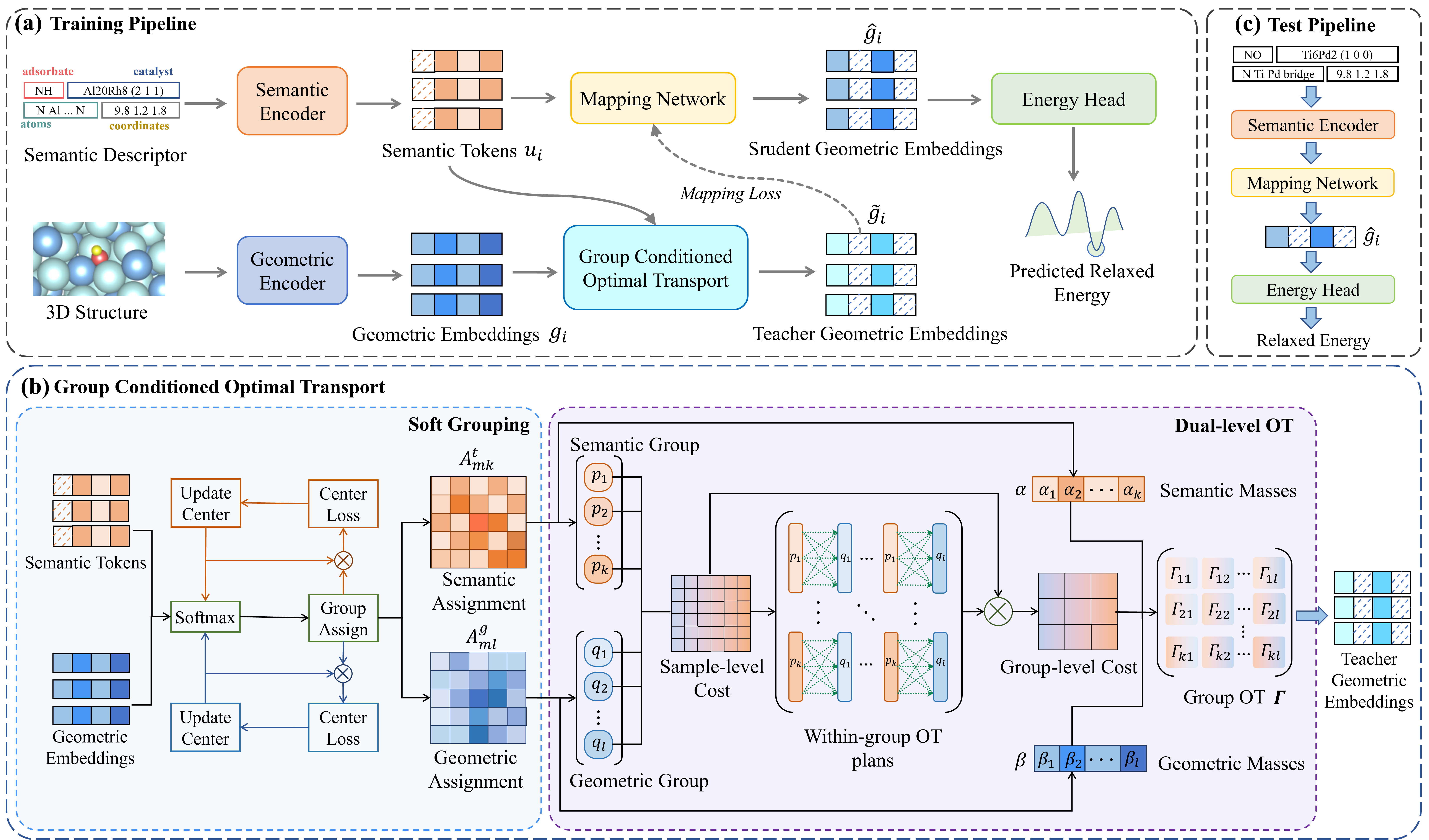}
    \caption{(a) Overview of {\em GOAT}. During training, semantic descriptors and 3D structures are encoded in parallel; GCOT constructs fixed geometric teacher embeddings for mapping and energy learning. (b) GCOT uses modality-specific soft grouping and group-conditioned transport to build the teacher geometric embeddings. (c) At inference, the geometric branch and GCOT module are removed, and the relaxed adsorption energy is predicted from the semantic branch alone.}
    \label{fig:framework}
\end{figure*}

\subsection{Framework}
\label{subsec:overall_framework}

As shown in \cref{fig:framework} (a), during training, the semantic descriptor is processed by the semantic encoder. The corresponding 3D adsorption structure is encoded by a frozen geometric encoder. The semantic and geometric branches are then coupled by a group-conditioned optimal transport module, which establishes a mapping from the semantic space to the geometric space and constructs teacher geometric embeddings. Subsequently, a mapping network projects the semantic tokens into predicted student geometric embeddings, which are supervised by the teacher geometric embeddings. This mapping network serves as a parametric approximation of the transport procedure, enabling text-only inference with high efficiency.
At test time, as illustrated in Figure~\ref{fig:framework}(c), a sample is processed by the semantic encoder, followed by the mapping network and the energy head, enabling fast relaxed energy prediction without requiring geometric inputs. In what follows, we describe each of these modules in detail.





\paragraph{Geometric encoder.}
We employ a frozen geometric encoder based on EquiformerV2 to encode 3D adsorption structure. For each atom $p$, let $z_p$ denote its atomic type and
$\mathbf{x}_p\in\mathbb{R}^{3}$ its Cartesian coordinate. The initial node state is given by
an atomic embedding $\mathbf{h}_p^{(0)}=\mathrm{Embed}(z_p)$. Under periodic boundary
conditions, local geometric interactions are computed from relative displacements
$\mathbf{r}_{pq\mathbf{k}}=\mathbf{x}_p-(\mathbf{x}_q+\mathbf{L}\mathbf{k})$, where
$\mathbf{L}\in\mathbb{R}^{3\times 3}$ is the lattice matrix and
$\mathbf{k}\in\mathbb{Z}^{3}$ is the cell offset. The node features are updated over the
local neighborhood $\mathcal{N}(p)$ as

\begin{equation}
\mathbf{h}_p^{(t+1)}
=
\Phi^{(t)}
\left(
\mathbf{h}_p^{(t)},\sum_{q\in\mathcal{N}(p)}\Psi^{(t)}
\big(
\mathbf{h}_p^{(t)},\mathbf{h}_q^{(t)},
\mathbf{r}_{pq\mathbf{k}},\|\mathbf{r}_{pq\mathbf{k}}\|_2
\big)
\right)
\end{equation}

where $\Psi^{(t)}$ is the geometric message function and $\Phi^{(t)}$ is the node update
function. This makes the representation depend on relative local geometry rather than
absolute position. The node features are as follows $\mathbf{F}_i^{\mathrm{geo}}=
[\mathbf{h}_1^{(T)},\dots,\mathbf{h}_{N_i}^{(T)}]^{\top}\in\mathbb{R}^{N_i\times d_g}$. Finally, the geometric embedding is obtained by mean pooling, $\mathbf{g}_i=\mathrm{MeanPool}(\mathbf{F}_i^{\mathrm{geo}})\in\mathbb{R}^{d_g}$.

\paragraph{Semantic encoder.}
The semantic descriptor is a structured sequence of the adsorption environment: $S_i=\mathrm{Tokenizer}(\mathrm{Ad}_i \oplus \mathrm{Bu}_i \oplus \mathrm{Mi}_i \oplus \mathrm{Mo}_i \oplus \mathrm{Po}_i)$, where $\mathrm{Ad}_i$ is the identity of the adsorbate, $\mathrm{Bu}_i$ is the bulk composition, $\mathrm{Mi}_i$ is the Miller index, $\mathrm{Mo}_i$ is the interaction-motif sequence and $\mathrm{Po}_i$ is the coordinate sequence of the adsorbate. Here, $\oplus$ denotes the ordered string concatenation before tokenization. If the descriptor contains $B_i$ binding motifs and the $b$-th motif contains $M_{ib}$ secondary neighbor groups, the motif term is extracted from the binding graph:
\begin{equation}
\mathrm{Mo}_i=
\bigoplus_{b=1}^{B_i}
\left(
[\mathrm{ae}_{ib}\oplus \mathrm{pr}_{ib}\oplus \mathrm{st}_{ib}]
\oplus
\bigoplus_{m=1}^{M_{ib}} [\mathrm{se}_{ibm}]
\right),
\end{equation}
where $\mathrm{ae}_{ib}$ denotes the bound adsorbate atom, $\mathrm{pr}_{ib}$ denotes the primary interacting surface
atoms, $\mathrm{st}_{ib}$ denotes the type of site, and $\mathrm{se}_{ibm}$ denotes the secondary neighboring atoms associated with the corresponding surface atom. The descriptor is chemically interpretable and deterministic, but not injective; it preserves adsorption-relevant local semantics while discarding part of the full 3D geometry.

The descriptor $S_i$ is processed by a CatBERTa-initialized Transformer based on the RoBERTa architecture~\cite{vaswani2017attention,devlin2019bert,ock2023catberta}. Let $\mathbf{H}_i=f_{\mathrm{text}}(S_i)\in\mathbb{R}^{L_i\times d_t}$ denote the token representations, where $L_i$ is the token length and $d_t$ is the hidden dimension. The final semantic embedding is obtained by mean pooling, $\mathbf{u}_i=\mathrm{MeanPool}(\mathbf{H}_i)$.



\paragraph{Group-conditioned optimal transport alignment.}

Group Conditioned optimal transport (GCOT) alignment aims to establish an instance-level one-to-one correspondence between each textual descriptor and its own geometry~\cite{peyre2019computationalot,courty2017otda,damodaran2018deepjdot}. However, directly matching instances could be challenging. We therefore adopt a dual-level approach. As shown by the t-SNE projection in \cref{t-sne} (a), geometric features form several groups (we set $K=9$, validated by ablation studies). The GCOT module first aligns the semantic and geometric spaces at this coarse group level. Within each matched group, it then performs fine-grained alignment to achieve instance-level correspondence.

Despite presenting several groups, instead of hard grouping, we adopt a soft grouping approach, where each sample is assigned a score representing its membership to each group. This avoids the instability of hard partitioning. 
For a set of learnable group centers $\mathbf{C}^{t}=[\mathbf{c}_1^{t},\dots,\mathbf{c}_K^{t}]^{\top}\in\mathbb{R}^{K\times d_a}$,
where each center $\mathbf{c}_k^{t}\in\mathbb{R}^{d_a}$ serves as a prototype of one semantic representation, the semantic assignment matrix $\mathbf{A}^{t}\in\mathbb{R}^{N\times K}$ is defined by
\begin{equation}
\mathbf{A}^{t}_{ik}
=
\frac{\exp({\mathbf{u}}_i^{\top} \mathbf{c}_k^{t}/\tau_h)}
{\sum_{k'=1}^{K}\exp({\mathbf{u}}_i^{\top} \mathbf{c}_{k'}^{t}/\tau_h)},
\end{equation}
where the entry $\mathbf{A}^{t}_{ik}$ measures the soft membership of sample $i$ to semantic group $k$. Since the assignment is produced by a row-wise softmax, each row $\mathbf{A}^{t}_{i:}$ forms a probability distribution over the $K$ centers. A larger value of $\mathbf{A}^{t}_{ik}$ indicates that ${\mathbf{u}}_i$ is more compatible with the prototype $\mathbf{c}_k^{t}$. The centers are learned by requiring these prototypes to reconstruct the semantic training representations while avoiding prematurely collapsed assignments. Let ${\mathbf{U}}=[{\mathbf{u}}_1,\dots,{\mathbf{u}}_N]^{\top}$. We optimize $\mathbf{C}^{t}$ through
\begin{equation}
\min_{\mathbf{C}^{t}}
\left\|
\mathbf{A}^{t} \mathbf{C}^{t}-{\mathbf{U}}
\right\|_{F}^{2}
-
\lambda_h \frac{1}{N}\sum_{i=1}^{N} H(\mathbf{A}^{t}_{i:}),
\end{equation}
where $\tau_h$ is the assignment temperature, $\lambda_h$ is the entropy weight, and $H(\cdot)$ is the Shannon entropy. The reconstruction term encourages each semantic representation to be approximated by a convex combination of the learned centers, so that the centers capture recurring coarse semantic patterns in the dataset. The entropy term prevents the assignments from collapsing too early to nearly one-hot partitions, which improves the stability and coverage of the subsequent group-level transport. The geometric assignment matrix $\mathbf{A}^{g}\in\mathbb{R}^{N\times K}$ is defined analogously from ${\mathbf{G}}=[{\mathbf{g}}_1,\dots,{\mathbf{g}}_N]^{\top}$ as
\begin{equation}
\mathbf{A}^{g}_{j\ell}
=
\frac{\exp({\mathbf{g}}_j^{\top} \mathbf{c}_{\ell}^{g}/\tau_h)}
{\sum_{\ell'=1}^{K}\exp({\mathbf{g}}_j^{\top} \mathbf{c}_{\ell'}^{g}/\tau_h)},
\end{equation}

We then calculate $\alpha_k=\frac{1}{N}\sum_{i=1}^{N}\mathbf{A}^{t}_{ik}$, $\beta_{\ell}=\frac{1}{N}\sum_{j=1}^{N}\mathbf{A}^{g}_{j\ell}$,
These quantities, $\alpha_k$ and $\beta_{\ell}$ indicate how much of the semantic and geometric "soft mass" falls into each group. They are then used as the marginals for the group-level transport, so that the alignment between coarse semantic and geometric regimes accounts for the relative mass of each group.


The next step resolves fine-grained matching within each candidate semantic--geometric regime pair. We first define the sample-level cross-modal cost matrix $\mathbf{C}\in\mathbb{R}^{N\times N}$ as $\mathbf{C}_{ij}=\|{\mathbf{u}}_i-{\mathbf{g}}_j\|_2^2$. Here, $\mathbf{C}_{ij}$ is the squared Euclidean matching cost between ${\mathbf{u}}_i$ and ${\mathbf{g}}_j$. This cost matrix provides the basic fine-grained matching signal used by the subsequent within-group OT problems. For a fixed group pair $(k,\ell)$, we normalize the soft memberships within the two groups to obtain conditional masses, $p_i^{(k)}=
\frac{\mathbf{A}^{t}_{ik}}{\sum_{i'=1}^{N}\mathbf{A}^{t}_{i'k}}$, $q_j^{(\ell)}=
\frac{\mathbf{A}^{g}_{j\ell}}{\sum_{j'=1}^{N}\mathbf{A}^{g}_{j'\ell}}$,
These two quantities define how much mass each sample contributes when matching this candidate semantic--geometric regime pair. We then solve the within-pair entropic OT problem
\begin{equation}
\mathbf{Q}^{(k,\ell)}
=
\operatorname*{argmin}_{\mathbf{Q}\in\Pi(\mathbf{p}^{(k)},\mathbf{q}^{(\ell)})}
\langle \mathbf{Q},\tilde{\mathbf{C}}\rangle-\varepsilon_s H(\mathbf{Q}),
\end{equation}
where $\Pi(\mathbf{p}^{(k)},\mathbf{q}^{(\ell)})$ is the set of transport plans with marginals $\mathbf{p}^{(k)}$ and $\mathbf{q}^{(\ell)}$, and $\tilde{\mathbf{C}}=\mathbf{C}/(\mathrm{mean}(\mathbf{C})+\delta)$ is the rescaled cost matrix used for numerical stability. Here, $\mathbf{Q}^{(k,\ell)}_{ij}$ is the amount of transport mass assigned from semantic sample $i$ in group $k$ to geometric sample $j$ in group $\ell$. Intuitively, the optimizer assigns larger transport weights to sample pairs that are both important within their groups and have a smaller matching cost, while pairs with a higher cost receive weaker coupling. The entropy term, controlled by $\varepsilon_s>0$, keeps the plan smooth when several local matches are similarly plausible. The resulting plan therefore describes the fine-grained correspondence pattern between all semantic samples in group $k$ and all geometric samples in group $\ell$. Its transport cost
$\mathbf{D}_{k\ell}=\langle \mathbf{Q}^{(k,\ell)},\tilde{\mathbf{C}}\rangle$ is the weighted average cost of these pairwise correspondences, and serves as the compatibility score of the regime pair for the subsequent group-level transport.

The group-level transport lifts the matching problem from individual samples to coarse semantic--geometric regimes. While the sample-level transport $\mathbf{Q}^{(k,\ell)}$ measures how well two specific groups match at the sample level, the group-level transport decides how much total mass should be assigned from semantic group $k$ to geometric group $\ell$ across the full dataset. To this end, we collect the soft group masses into the vectors $\boldsymbol{\alpha}=(\alpha_1,\dots,\alpha_K)$ and $\boldsymbol{\beta}=(\beta_1,\dots,\beta_K)$, which describe how much probability mass each modality places on each coarse regime. We then solve
\begin{equation}
\boldsymbol{\Gamma}
=
\operatorname*{argmin}_{\boldsymbol{\Gamma}\in\Pi(\boldsymbol{\alpha},\boldsymbol{\beta})}
\langle \boldsymbol{\Gamma}, \mathbf{D}\rangle-\varepsilon_c H(\boldsymbol{\Gamma}),
\end{equation}
where $\boldsymbol{\Gamma}_{k\ell}$ is the transport mass from semantic group $k$ to geometric group $\ell$, and $\varepsilon_c>0$ is the group-level entropic coefficient. Intuitively, the optimizer assigns more mass to regime pairs with larger global mass and smaller compatibility cost $\mathbf{D}_{k\ell}$, so that strongly compatible coarse regimes are aligned more tightly, whereas mismatched regimes receive weaker coupling. The resulting $\boldsymbol{\Gamma}$ therefore provides the coarse group correspondence that governs the final global transport plan. 

The global sample-level transport plan is assembled by combining this regime-level decision with the within-pair refinements,
\begin{equation}
\mathbf{T}=\sum_{k=1}^{K}\sum_{\ell=1}^{K}\boldsymbol{\Gamma}_{k\ell}\mathbf{Q}^{(k,\ell)}.
\end{equation}
In this way, $\boldsymbol{\Gamma}$ suppresses mismatched transport across incompatible regimes, while $\mathbf{Q}^{(k,\ell)}$ preserves fine-grained sample correspondence inside plausible regime pairs. 


The final step converts the global transport plan into a fixed teacher geometric embedding for each training descriptor. After row normalization, each row of $\mathbf{T}$ becomes a probability distribution over geometric samples, and the teacher geometric embedding is defined by barycentric projection:
$\tilde{\mathbf{g}}_i=\sum_{j=1}^{N}{\mathbf{T}}_{ij}{\mathbf{g}}_j$.
Under the squared Euclidean cost, this embedding is equivalently the minimizer of $\operatorname*{argmin}_{\mathbf{g}}\sum_{j=1}^{N}{\mathbf{T}}_{ij}\|\mathbf{g}-{\mathbf{g}}_j\|_2^2$. Together, these expressions show that each training descriptor is assigned a transport-induced geometric prototype rather than a hard one-to-one match.

Therefore, $\tilde{\mathbf{g}}_i$ is a transport-induced geometric Fr\'echet mean rather than a hard one-to-one match. The set of teacher geometric embeddings $\{\tilde{\mathbf{g}}_i\}_{i=1}^{N}$ is computed offline and kept fixed during optimization, which provides stable geometry-guided supervision for the mapping network introduced in the next subsection.


\subsection{Learning Objectives}
\label{subsec:objective}

\paragraph{Explicit mapping supervision.}
GCOT yields fixed teacher geometric embeddings, but it does not provide a parametric predictor for unseen descriptors. We therefore train $M_{\phi}$ to approximate this mapping rule with a single forward pass at inference. For each minibatch $\mathcal{B}$, the semantic encoder produces $\mathbf{u}_i$ from $S_i$, the mapping network predicts the student geometric embedding $\hat{\mathbf{g}}_i=M_{\phi}(\mathbf{u}_i)$, and the corresponding teacher geometric embedding $\tilde{\mathbf{g}}_i$ is retrieved from the teacher embedding table. The mapping loss is
\begin{equation}
\begin{split}
\mathcal{L}_{\mathrm{map}}
&=
\lambda_{\mathrm{mse}}\frac{1}{|\mathcal{B}|}\sum_{i\in\mathcal{B}}\|\hat{\mathbf{g}}_i-\tilde{\mathbf{g}}_i\|_2^2 \\
&\quad +
\lambda_{\mathrm{cos}}\frac{1}{|\mathcal{B}|}\sum_{i\in\mathcal{B}}
\left(1-\frac{\hat{\mathbf{g}}_i^\top \tilde{\mathbf{g}}_i}{\|\hat{\mathbf{g}}_i\|_2\|\tilde{\mathbf{g}}_i\|_2}\right),
\end{split}
\end{equation}
where $\lambda_{\mathrm{mse}}$ and $\lambda_{\mathrm{cos}}$ are the balancing term. The Euclidean term matches position in the target space, and the cosine term stabilizes direction. Supervision is applied to $\tilde{\mathbf{g}}_i$ rather than the raw frozen embedding $\mathbf{g}_i$, so the learned map follows the semantics-compatible embedding by GCOT.

\paragraph{Energy regression.}
The relaxed adsorption energy is predicted from $\hat{\mathbf{g}}_i$ by a head $h(\cdot)$, with $\hat{\bar{y}}_i=h(\hat{\mathbf{g}}_i)$. We normalize the target by $\bar{y}_i=(y_i-\mu)/\sigma$ and use the regression loss $\mathcal{L}_{\mathrm{energy}}=\frac{1}{|\mathcal{B}|}\sum_{i\in\mathcal{B}}\left|\hat{\bar{y}}_i-\bar{y}_i\right|$. The overall objective is $\mathcal{L}=\mathcal{L}_{\mathrm{map}}+\lambda \mathcal{L}_{\mathrm{energy}}$. The trainable components are the semantic encoder, the mapping network, and the regression head; the geometric encoder and the GCOT-derived embeddings remain fixed.

\subsection{Theoretical Analysis}
\label{subsec:theory}

Our theoretical analysis asks two questions: when does GCOT recover the correct group correspondence, and how do transport errors affect prediction? Full proofs are given in Supplementary Section 1. Let $\Delta_{\min}$ denote the cost gap between the correct group matching and the best incorrect group matching. A larger $\Delta_{\min}$ means that semantic groups and geometric groups are easier to distinguish, so the correct group correspondence is more stable. Let $\varepsilon_{\mathrm{gcot}}$ denote the total transport error, namely the mismatch caused by sending mass to wrong groups or to wrong samples within a matched group pair. This transport error perturbs the teacher geometric embeddings and yields
\begin{equation}
|\hat{\bar y}_i-\bar y_i|
\le
L_h\|\hat{\mathbf{g}}_i-\tilde{\mathbf{g}}_i\|_2
+
L_h N R_g\,\varepsilon_{\mathrm{gcot}}.
\end{equation}
The first term is the mapping error, and the second term is the error inherited from transport. When $\Delta_{\min}$ is small, different group matchings have similar cost, the group correspondence becomes ambiguous, and the teacher geometric embeddings become less informative.



\section{Experiments}



\paragraph{Datasets.}
We evaluate on two Open Catalyst Project benchmarks. OC20Dense tests high-throughput screening: given multiple configurations for each adsorption system, models identify the global minimum-energy structure. For relaxed-energy prediction, we use OC20 IS2RE at 10k, 100k, and full scale, evaluated on ID, OOD$_{\text{ads}}$, OOD$_{\text{cat}}$, OOD$_{\text{both}}$, and their merged Total split.

\begin{table*}[th]
\centering
\setlength{\tabcolsep}{0.7mm}
\small
\begin{tabular}{@{}l L{0.16\textwidth} cccccc@{}}
\toprule
\multicolumn{1}{c}{\multirow{2}{*}{Data Size}} &
\multicolumn{1}{c}{\multirow{2}{*}{Model}} &
\multicolumn{3}{c}{\textbf{Screening Metrics}} &
\multicolumn{2}{c}{\textbf{Error Metrics}} &
\multicolumn{1}{c}{\textbf{Efficiency}} \\
\cmidrule(lr){3-5} \cmidrule(lr){6-7} \cmidrule(lr){8-8}
& & Exact $\uparrow$ & Within 0.10 eV $\uparrow$ & Top-3 Hit $\uparrow$ & Mean Gap [eV] $\downarrow$ & Median Gap [eV] $\downarrow$ & Forward samples/s $\uparrow$ \\
\midrule
10k & CatBERTa & 0.153$_{\pm0.016}$ & 0.371$_{\pm0.011}$ & 0.419$_{\pm0.007}$ & 0.494$_{\pm0.014}$ & 0.154$_{\pm0.022}$ & \textbf{486.72$_{\pm36.67}$} \\
10k & GAP & 0.165$_{\pm0.012}$ & 0.360$_{\pm0.013}$ & 0.437$_{\pm0.033}$ & 0.535$_{\pm0.025}$ & 0.167$_{\pm0.027}$ & 477.62$_{\pm46.14}$ \\
10k & CGCNN & 0.123$_{\pm0.008}$ & 0.384$_{\pm0.010}$ & 0.348$_{\pm0.006}$ & 0.508$_{\pm0.008}$ & 0.229$_{\pm0.018}$ & 352.18$_{\pm26.67}$ \\
10k & DimeNet++ & 0.163$_{\pm0.011}$ & 0.444$_{\pm0.009}$ & 0.443$_{\pm0.009}$ & 0.378$_{\pm0.024}$ & 0.160$_{\pm0.009}$ & 212.78$_{\pm19.95}$ \\
10k & EquiformerV2 & 0.121$_{\pm0.008}$ & 0.357$_{\pm0.006}$ & 0.331$_{\pm0.016}$ & 0.536$_{\pm0.019}$ & 0.282$_{\pm0.021}$ & 20.36$_{\pm1.16}$ \\
10k & Graphormer & 0.150$_{\pm0.008}$ & 0.433$_{\pm0.013}$ & 0.423$_{\pm0.016}$ & 0.390$_{\pm0.008}$ & 0.167$_{\pm0.021}$ & 311.13$_{\pm33.25}$ \\
10k & AdsMT & 0.110$_{\pm0.008}$ & 0.339$_{\pm0.009}$ & 0.310$_{\pm0.007}$ & 0.549$_{\pm0.010}$ & 0.317$_{\pm0.023}$ & 125.24$_{\pm18.35}$ \\
\rowcolor[gray]{0.9} 10k & {\em GOAT} & \textbf{0.176$_{\pm0.017}$} & \textbf{0.455$_{\pm0.013}$} & \textbf{0.464$_{\pm0.005}$} & \textbf{0.375$_{\pm0.012}$} & \textbf{0.146$_{\pm0.014}$} & 486.18$_{\pm28.66}$ \\
\midrule
460k & CatBERTa & 0.173$_{\pm0.023}$ & 0.410$_{\pm0.019}$ & 0.475$_{\pm0.026}$ & 0.445$_{\pm0.014}$ & 0.204$_{\pm0.012}$ & \textbf{486.52$_{\pm47.67}$} \\
460k & GAP & 0.182$_{\pm0.014}$ & 0.450$_{\pm0.015}$ & 0.444$_{\pm0.019}$ & 0.409$_{\pm0.004}$ & 0.290$_{\pm0.022}$ & 472.90$_{\pm67.18}$ \\
460k & CGCNN & 0.185$_{\pm0.018}$ & 0.425$_{\pm0.023}$ & 0.540$_{\pm0.018}$ & 0.396$_{\pm0.019}$ & 0.169$_{\pm0.034}$ & 355.34$_{\pm31.74}$ \\
460k & DimeNet++ & 0.214$_{\pm0.020}$ & 0.459$_{\pm0.013}$ & 0.569$_{\pm0.017}$ & 0.356$_{\pm0.022}$ & 0.135$_{\pm0.009}$ & 205.32$_{\pm18.11}$ \\
460k & EquiformerV2 & 0.221$_{\pm0.005}$ & 0.442$_{\pm0.005}$ & 0.561$_{\pm0.023}$ & 0.375$_{\pm0.006}$ & 0.173$_{\pm0.017}$ & 20.17$_{\pm2.66}$ \\
460k & Graphormer & 0.223$_{\pm0.013}$ & 0.473$_{\pm0.009}$ & 0.572$_{\pm0.017}$ & 0.353$_{\pm0.005}$ & \textbf{0.102$_{\pm0.007}$} & 313.53$_{\pm18.39}$ \\
460k & AdsMT & 0.196$_{\pm0.010}$ & 0.419$_{\pm0.030}$ & 0.543$_{\pm0.015}$ & 0.376$_{\pm0.010}$ & 0.179$_{\pm0.019}$ & 127.61$_{\pm11.00}$ \\
\rowcolor[gray]{0.9} 460k & {\em GOAT} & \textbf{0.231$_{\pm0.004}$} & \textbf{0.480$_{\pm0.011}$} & \textbf{0.576$_{\pm0.011}$} & \textbf{0.349$_{\pm0.004}$} & 0.112$_{\pm0.009}$ & 481.57$_{\pm37.31}$ \\
\bottomrule
\end{tabular}
\caption{High-throughput adsorption configuration screening results on the 500-system OC20Dense benchmark. All models are directly evaluated on OC20Dense without retraining on the dense benchmark. Higher is better for screening success and throughput metrics, while lower is better for error metrics. The best result in each column is shown in \textbf{bold}.}
\label{oc20dense_screening}
\end{table*}

\paragraph{Evaluation metrics.}
For energy prediction, we report MAE, RMSE, and SR, measuring absolute error, error dispersion, and tolerance-based accuracy. For OC20Dense, system-level screening metrics include Exact, Within-0.10 eV, and Top-3 Hit; Mean/Median Gap quantify suboptimal-selection cost. We also report inference time and Forward samples/s. Detailed definitions are in Supplementary Section 2.3.


\paragraph{Baselines.}
We compare {\em GOAT} with CatBERTa~\cite{ock2023catberta}; structure-based CGCNN~\cite{xie2018cgcnn}, DimeNet++~\cite{gasteiger2020dimenetpp}, EquiformerV2~\cite{equiformer_v2}, and Graphormer~\cite{ying2021transformers}; and multimodal GAP~\cite{ock2024multimodal} and AdsMT~\cite{chen2025adsmt}. We use official IS2RE results or checkpoints for CGCNN and DimeNet++, and reproduce the remaining methods from official code with publicly available pretrained weights where applicable. Further implementation details and hyperparameters are provided in Supplementary Section 2.4.

\subsection{Results and Discussion}


\paragraph{Screening capability.}

As shown in \cref{oc20dense_screening}, on the 10k scale, {\em GOAT} achieves the best performance across all metrics (Exact rate, Within 0.10 eV rate, Top-3 Hit, Mean Gap, and Median Gap). At the 460k scale, {\em GOAT} remains the strongest overall method, attaining the highest Exact rate, Within 0.10 eV rate, and Top-3 Hit, as well as the lowest Mean Gap. Moreover, {\em GOAT} maintains high inference throughput and runs substantially faster than structurally complex geometric baselines, while preserving stronger screening accuracy.

\begin{figure*}[t!]
    \centering
    \includegraphics[width=1.0\textwidth]{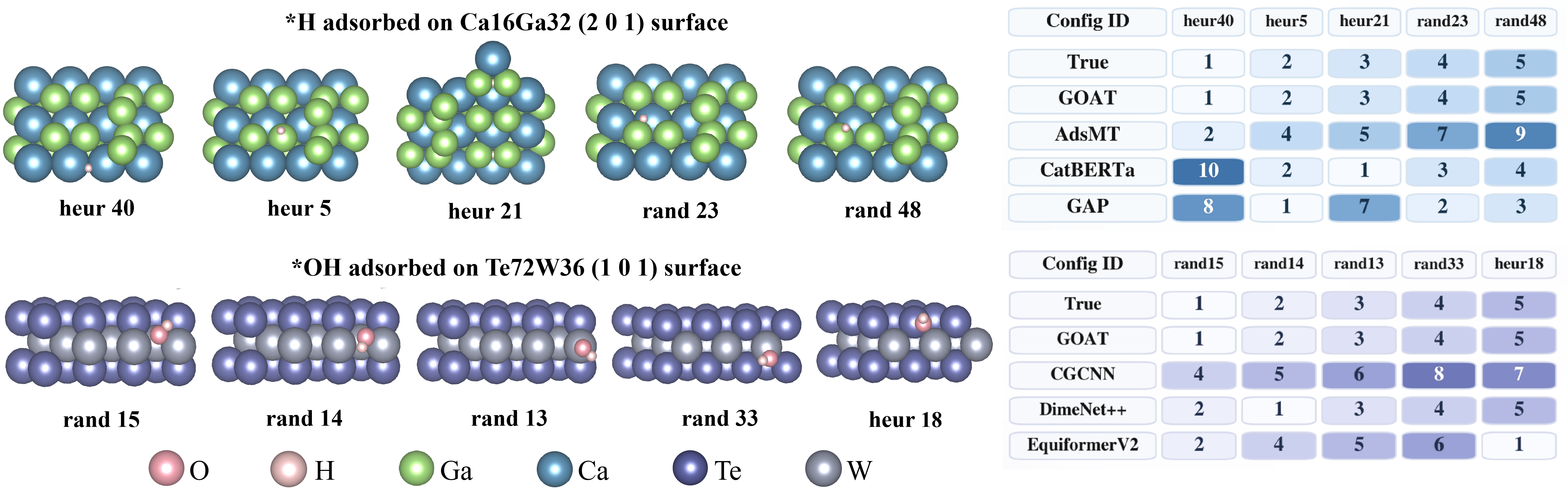}
    \caption{Visualization of top-ranked configurations in two sampled screening systems, with side-by-side comparison of true and predicted relaxed adsorption energy ranks across different models.}
    \label{fig:visualization}
\end{figure*}

Complementary rank-error analysis across four randomly systems indicates that {\em GOAT} more faithfully preserves the configuration DFT ordering, rather than merely identifying the global minimum. \cref{fig:visualization} further visualizes two randomly sampled screening systems by showing the top-5 candidate configurations per system, along with their true ranks and predicted ranks from {\em GOAT} and the baselines. Across these cases, {\em GOAT} tracks the DFT ordering more closely, with smaller rank deviations and better alignment to the true screening preference.


\paragraph{Prediction accuracy.}
The supplementary Figure 1 shows that {\em GOAT} achieves the strongest prediction accuracy in the low-data regime, with consistently low errors across evaluation splits. \Cref{rmse} further shows that {\em GOAT} attains the lowest overall RMSE and the highest success rate. As training scale increases, {\em GOAT} stays strong on ID and OOD$_{\text{cat}}$, while geometric models yield lower errors on other splits. The 460k regime details is reported in Supplementary Section 3.1.


Pure geometric models learn from high-dimensional, fine-grained 3D structures and can be sensitive to small geometric perturbations. In contrast, structured descriptors explicitly encode key adsorption factors. {\em GOAT} further aligns geometry within similar adsorption regimes and uses transport-weighted centroid teacher embeddings rather than raw same-sample geometric targets. This produces smoother, semantically compatible geometry-guided supervision, allowing the model to combine semantic guidance with fine-grained geometric cues for improved prediction accuracy.

\begin{table*}[t!] 
\centering
\setlength{\tabcolsep}{10pt} 
    \small
    \begin{tabular}{ll ccccc c}
    \toprule
    \multicolumn{2}{c}{} & \multicolumn{5}{c}{\textbf{RMSE [eV] $\downarrow$}} & \textbf{SR (\%) $\uparrow$} \\
    \cmidrule(lr){3-7} \cmidrule(lr){8-8}
    Data Size & Model & Total & ID & OOD$_{\text{ads}}$ & OOD$_{\text{cat}}$ & OOD$_{\text{both}}$ & Total \\
    \midrule
    10k & Graphormer & 1.412$_{\pm0.012}$ & 1.451$_{\pm0.009}$ & 1.423$_{\pm0.014}$ & 1.396$_{\pm0.007}$ & 1.379$_{\pm0.011}$ & 7.3$_{\pm0.8}$ \\
    10k & CatBERTa & 1.309$_{\pm0.008}$ & 1.384$_{\pm0.006}$ & 1.353$_{\pm0.009}$ & 1.290$_{\pm0.005}$ & 1.209$_{\pm0.007}$ & 8.1$_{\pm0.5}$ \\
    10k & GAP & 1.276$_{\pm0.006}$ & 1.322$_{\pm0.009}$ & 1.287$_{\pm0.005}$ & 1.251$_{\pm0.008}$ & 1.244$_{\pm0.007}$ & 9.2$_{\pm0.4}$ \\
    10k & AdsMT & 1.248$_{\pm0.009}$ & 1.293$_{\pm0.011}$ & 1.268$_{\pm0.008}$ & 1.227$_{\pm0.006}$ & 1.203$_{\pm0.005}$ & \textbf{9.8$_{\pm0.6}$} \\
    10k & CGCNN & 1.377$_{\pm0.014}$ & 1.463$_{\pm0.011}$ & 1.416$_{\pm0.015}$ & 1.389$_{\pm0.010}$ & 1.240$_{\pm0.013}$ & 7.5$_{\pm0.9}$ \\
    10k & DimeNet++ & 1.301$_{\pm0.007}$ & 1.368$_{\pm0.005}$ & 1.400$_{\pm0.008}$ & 1.233$_{\pm0.006}$ & 1.203$_{\pm0.004}$ & 8.5$_{\pm0.4}$ \\
    10k & EquiformerV2 & 1.232$_{\pm0.010}$ & 1.333$_{\pm0.008}$ & 1.319$_{\pm0.009}$ & 1.163$_{\pm0.006}$ & 1.124$_{\pm0.005}$ & 9.0$_{\pm0.6}$ \\
    \rowcolor[gray]{0.9} 10k & {\em GOAT} & \textbf{1.127$_{\pm0.016}$} & \textbf{1.055$_{\pm0.013}$} & \textbf{1.221$_{\pm0.014}$} & \textbf{1.097$_{\pm0.009}$} & \textbf{1.121$_{\pm0.016}$} & \textbf{9.8$_{\pm0.4}$} \\
    \midrule
    100k & Graphormer & 1.087$_{\pm0.009}$ & 1.062$_{\pm0.006}$ & 1.124$_{\pm0.011}$ & 1.081$_{\pm0.008}$ & 1.080$_{\pm0.005}$ & 11.8$_{\pm0.6}$ \\
    100k & CatBERTa & 1.277$_{\pm0.015}$ & 1.235$_{\pm0.013}$ & 1.419$_{\pm0.014}$ & 1.145$_{\pm0.012}$ & 1.309$_{\pm0.011}$ & 8.7$_{\pm0.9}$ \\
    100k & GAP & 1.103$_{\pm0.008}$ & 1.084$_{\pm0.006}$ & 1.147$_{\pm0.009}$ & 1.076$_{\pm0.005}$ & 1.104$_{\pm0.007}$ & 10.6$_{\pm0.5}$ \\
    100k & AdsMT & 1.055$_{\pm0.006}$ & 1.041$_{\pm0.008}$ & \textbf{1.082$_{\pm0.005}$} & 1.029$_{\pm0.007}$ & 1.067$_{\pm0.004}$ & 11.4$_{\pm0.4}$ \\
    100k & CGCNN & 1.063$_{\pm0.011}$ & 1.098$_{\pm0.009}$ & 1.098$_{\pm0.012}$ & 1.008$_{\pm0.008}$ & 1.047$_{\pm0.010}$ & 10.5$_{\pm0.7}$ \\
    100k & DimeNet++ & 1.046$_{\pm0.007}$ & 1.044$_{\pm0.005}$ & 1.159$_{\pm0.008}$ & 0.962$_{\pm0.006}$ & 1.018$_{\pm0.004}$ & 11.3$_{\pm0.5}$ \\
    100k & EquiformerV2 & 1.056$_{\pm0.008}$ & 1.064$_{\pm0.006}$ & 1.142$_{\pm0.009}$ & 1.001$_{\pm0.007}$ & \textbf{1.015$_{\pm0.005}$} & 11.8$_{\pm0.5}$ \\
    \rowcolor[gray]{0.9} 100k & {\em GOAT} & \textbf{1.042$_{\pm0.008}$} & \textbf{0.882$_{\pm0.009}$} & 1.169$_{\pm0.004}$ & \textbf{0.918$_{\pm0.006}$} & 1.102$_{\pm0.010}$ & \textbf{11.9$_{\pm0.2}$} \\
    \bottomrule
    \end{tabular}
\caption{RMSE and Success Rate (SR) for energy prediction across various models. SR is defined as the percentage of samples with an absolute energy error within $\pm0.1$ eV relative to DFT calculations. The best results are \textbf{bold}. All models are trained and tested under the same configurations.}
\label{rmse}
\end{table*}



\begin{figure*}[t!]
    \centering
    \includegraphics[width=1.0\textwidth]{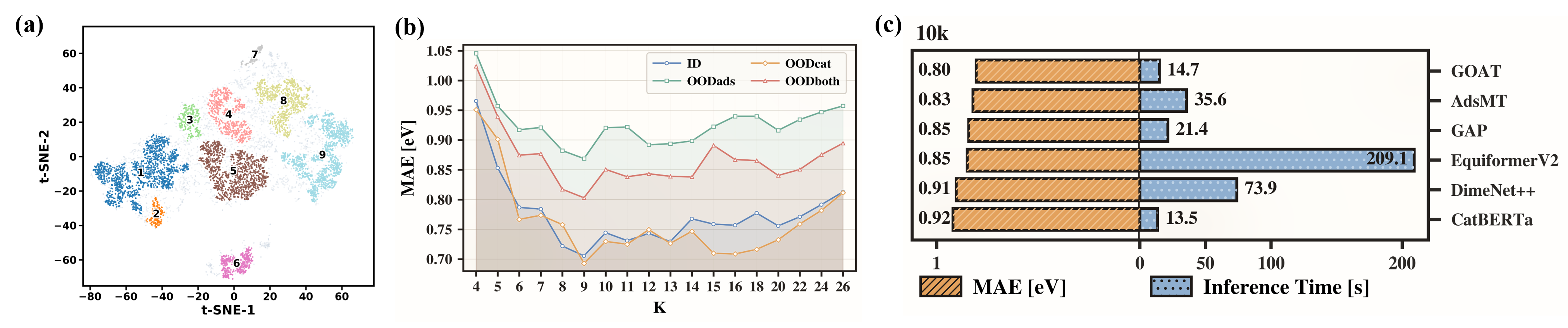}
    \caption{(a) t-SNE visualization of geometric anchors in OC20 IS2RE, suggesting about nine coarse regions and motivating $K=9$ in GCOT. (b) MAE on four splits under different choices of the group number $K$ in GCOT. (c) The comparison of total MAE and inference time across six models. }
    \label{fig:time}
    \label{fig:ablation2}
    \label{t-sne}
\end{figure*}

\begin{figure*}[t!]
    \centering
    \includegraphics[width=1.0\textwidth]{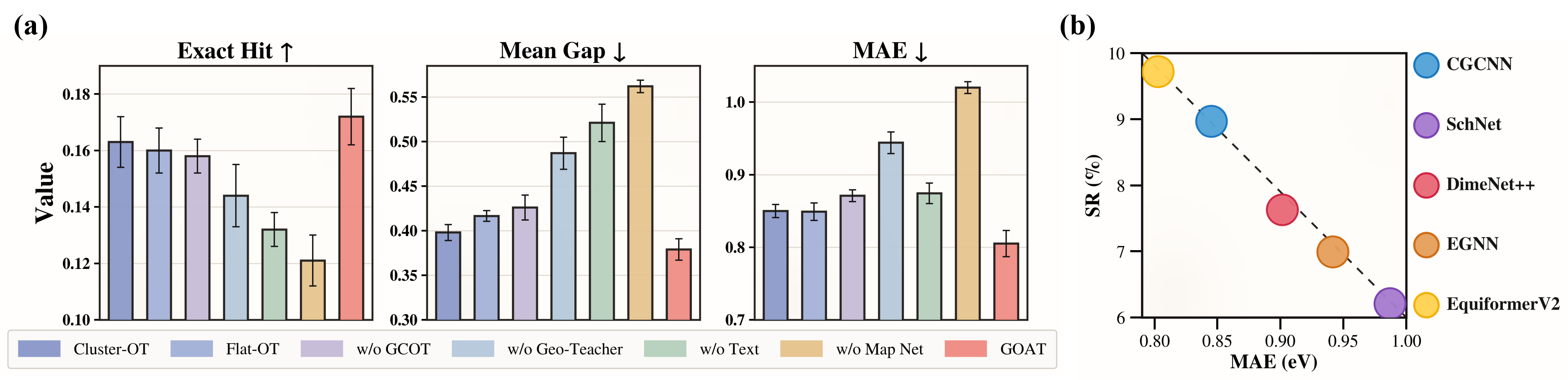}
    \caption{(a) Ablation study of different model variants. (b) SR and MAE of the proposed framework with different geometric encoders, where SR denotes the percentage of samples with an absolute energy error within 0.1 eV.}
    \label{ablation1}
\end{figure*}

\paragraph{Inference cost.}
As shown in \cref{fig:time} (c), relative to the other multimodal and geometric baselines, {\em GOAT} reduces the inference time by about 31\% compared to GAP, 59\% compared to AdsMT, 80\% compared to DimeNet++, and 93\% compared to EquiformerV2. Although CatBERTa is marginally faster, its prediction error is clearly higher. These results show that {\em GOAT} offers a more favorable trade-off between prediction accuracy and inference cost than the baselines.

\subsection{Ablation Studies}

We analyze the main components of the proposed framework in \cref{ablation1}(a). Removing geometry-guided supervision ({\em w/o Geo-Teacher}) reduces the model to pure text regression, while {\em w/o Text} keeps only the geometric predictor. Both are weaker than {\em GOAT}. Replacing GCOT-derived teacher geometric embeddings with direct same-sample semantic-geometric pairing ({\em w/o GCOT}) degrades performance, indicating that GCOT provides more effective supervision than raw one-to-one regression. Removing the learnable mapping network ({\em w/o Map Net.}) causes a larger drop, showing that a fixed transport rule is insufficient for text-only prediction. Both {\em Flat-OT} (single-layer transport) and {\em Cluster-OT} (coarse group-level transport only) underperform the full model, confirming the value of group-conditioned transport.

We replace the geometric encoder within the same pipeline in \cref{ablation1}(b). EquiformerV2 gives the best overall trade-off, achieving the lowest MAE and the highest SR, and is therefore used in the full model. CGCNN remains competitive, whereas DimeNet++, EGNN, and especially SchNet perform worse. This result shows that the framework is compatible with different geometric encoders. We further study the effect of the group number $K$. As shown in \cref{fig:ablation2}(b), small $K$ leads to larger prediction error. Among all tested settings, $K=9$ yields the lowest overall error, consistent with the nine coarse regions suggested by \cref{t-sne}, validating our choice of $K$ in the final model.


\section{Conclusion} 

We presented an optimal transport-based framework that learns a mapping from textual descriptors to geometric structures, enabling geometry-free inference for high-throughput screening. By formulating the mapping as a group-conditioned optimal transport problem that operates at both the group and sample levels, our method establishes instance-level one-to-one correspondence between textual descriptions and their geometries. Once trained, the model predicts relaxed energies directly from text alone. On the initial structure-to-relaxed energy task, our method achieves accuracy comparable to geometric deep learning models while running more than 12$\times$ faster, demonstrating its potential for large-scale catalyst screening.


\section*{Acknowledgments}
This work was supported in part by the National Natural Science
Foundation of China under Grant No. 62606420, and in part by the
Fundamental Research Funds for the Central Universities under
Grant No. 20720250164.

\bibliography{aaai2027}


\clearpage
\onecolumn
\setcounter{section}{0}

\section*{Appendix}
The appendix is organized as follows:
\begin{itemize}[leftmargin=*]
    \item In Sec.~1, we provide the theoretical analysis and complete proofs for the GCOT correspondence, teacher perturbation, and prediction error bounds.
    \item In Sec.~2, we detail the experimental protocol, dataset statistics, evaluation metrics, baseline settings, and hyperparameter configurations.
    \item In Sec.~3, we present supplemental results, including full-scale RMSE/SR comparisons, Split-wise MAE Across Training Scales, inference-efficiency details, and additional screening visualizations.
    \item In Sec.~4, we provide background knowledge on catalytic adsorption energy prediction.
    \item In Sec.~5, we provide the core implementation of the GCOT teacher construction and text-to-geometry mapping modules.
\end{itemize}

\section{Theoretical Analysis}
\label{theory}
\label{subsec:app_theory}

This appendix provides detailed proofs for the theoretical claims stated in main text Section 3.3. The appendix follows the same logic as the main text and addresses the same two questions. The first question is when the group-level GCOT step recovers the correct semantic--geometric group correspondence. The second question is how errors in the transport plan affect the teacher geometric embeddings and, in turn, the final prediction. Since the method does not estimate a global transformation, the key objects are the group-level correspondence matrix, the assembled transport plan, and the barycentric teacher geometric embeddings induced by that plan.

\subsection{Preliminaries}
GCOT has two transport levels. For each semantic group $k$ and geometric group $\ell$, the sample-level OT problem produces a plan $Q^{(k,\ell)}$ and its corresponding cost $D_{k\ell}$. The group-level OT problem then uses the matrix $D\in\mathbb{R}^{K\times K}$ to decide how semantic groups should match geometric groups. After this group-level decision is made, the full sample-level transport plan is assembled as
\begin{equation}
T=\sum_{k=1}^K\sum_{\ell=1}^K \Gamma_{k\ell}Q^{(k,\ell)}.
\end{equation}
The teacher geometric embedding is finally obtained by averaging geometric samples with the normalized weights in the corresponding row of $T$.

To make the group-level argument easy to follow, we first consider the balanced case $\alpha_k=\beta_k=1/K$. Under this assumption, the rescaled group-level variable $P:=K\Gamma$ lies in the $K$-th Birkhoff polytope
\begin{equation}
\mathcal{B}_K := \{P\in\mathbb{R}_+^{K\times K}: P\mathbf{1}_K=P^\top\mathbf{1}_K=\mathbf{1}_K\},
\end{equation}
and the group-level correspondence problem becomes
\begin{equation}
L(D):=\operatorname*{argmin}_{P\in\mathcal{B}_K}\langle P,D\rangle.
\end{equation}
This means that the group-level step selects the permutation with the smallest total group-matching cost. After relabeling the groups if needed, we assume that the desired correspondence is the identity permutation, namely $P^\star=I_K$.

We use two cost matrices. The first is an ideal matrix $D^\star$, which gives the desired group correspondence. The second is the matrix $D$ that is actually used by GCOT. Their difference summarizes all distortions that appear before the group-level matching step. We measure this difference by
\begin{equation}
\varepsilon_D:=\|D-D^\star\|_\infty.
\end{equation}
For any permutation $\pi$, define its total group-matching cost as
\begin{equation}
S_\pi(D):=\sum_{k=1}^{K}D_{k,\pi(k)}.
\end{equation}
The identity permutation is preferred when $S_{\mathrm{id}}(D)$ is smaller than all competing costs. We therefore define the margin of a permutation and the minimum margin by
\begin{equation}
\Delta_\pi:=S_\pi(D^\star)-S_{\mathrm{id}}(D^\star),
\qquad
\Delta_{\min}:=\min_{\pi\neq\mathrm{id}}\Delta_\pi.
\end{equation}
A larger $\Delta_{\min}$ means that the correct group matching is more clearly separated from the incorrect ones.

\subsection{Regime Correspondence Identifiability}
We first explain how the group margin enters the group-level matching problem. The simplest perturbation is a swap of two groups, and this already reveals the basic structure of the condition.

\begin{lemma}[Swap-direction objective difference]
\label{lem:app-swap-direction}
For any pair of distinct indices $(k,\ell)$, let $P^{(k,\ell)}$ be the permutation matrix obtained from $P^\star=I_K$ by swapping columns $k$ and $\ell$, and let
\begin{equation}
V^{(k,\ell)}:=P^{(k,\ell)}-P^\star.
\end{equation}
Then
\begin{equation}
\langle D,V^{(k,\ell)}\rangle
=
D_{k\ell}+D_{\ell k}-D_{kk}-D_{\ell\ell}.
\end{equation}
\end{lemma}

\begin{proof}
The matrix $V^{(k,\ell)}$ has four nonzero entries: $-1$ at $(k,k)$ and $(\ell,\ell)$, and $+1$ at $(k,\ell)$ and $(\ell,k)$. Expanding the sample-level product over these four entries gives
\begin{equation}
\langle D,V^{(k,\ell)}\rangle
=
D_{k\ell}+D_{\ell k}-D_{kk}-D_{\ell\ell}.
\end{equation}
\end{proof}

Lemma~\ref{lem:app-swap-direction} has a direct interpretation. Swapping groups $k$ and $\ell$ becomes unfavorable exactly when the sum of the two cross costs is larger than the sum of the two diagonal costs. This motivates the local swap margin
\begin{equation}
\Delta_{k\ell}:=
D_{k\ell}+D_{\ell k}-D_{kk}-D_{\ell\ell}.
\end{equation}
If $\Delta_{k\ell}>0$, then the identity correspondence is better than swapping this specific pair of groups.

The next proposition gives the exact global condition.

\begin{proposition}[Permutation-margin criterion]
\label{prop:app-permutation-margin}
The identity correspondence $P^\star=I_K$ is the unique minimizer of $L(D^\star)$ if and only if
\begin{equation}
\Delta_\pi>0,
\qquad
\forall \pi\neq\mathrm{id}.
\end{equation}
\end{proposition}

\begin{proof}
By the Birkhoff--von Neumann theorem, every vertex of $\mathcal{B}_K$ is a permutation matrix, and the solution of the linear program $L(D^\star)$ is attained at a vertex. Let $P_\pi$ denote the permutation matrix associated with $\pi$. Then
\begin{equation}
\langle P_\pi,D^\star\rangle-\langle P^\star,D^\star\rangle
=
\sum_{k=1}^{K}D^\star_{k,\pi(k)}-\sum_{k=1}^{K}D^\star_{kk}
=
\Delta_\pi.
\end{equation}
Hence the identity permutation is the unique minimizer exactly when every competing permutation has strictly larger cost.
\end{proof}

Proposition~\ref{prop:app-permutation-margin} shows why $\Delta_{\min}$ is the right quantity to track. It is the smallest cost advantage of the correct group matching over all incorrect group matchings. If this minimum margin is large, the correct correspondence is robust.

The next theorem turns this observation into a stability statement for the actual cost matrix used by GCOT.

\begin{theorem}[Stable group correspondence under cost perturbation]
\label{thm:app-finite-disambiguity}
If
\begin{equation}
\Delta_{\min}>2K\varepsilon_D,
\end{equation}
then the group-level correspondence obtained from $D$ is still the identity permutation,
\begin{equation}
L(D)=I_K.
\end{equation}
\end{theorem}

\begin{proof}
Fix any non-identity permutation $\pi$. Since both $S_\pi(D)$ and $S_{\mathrm{id}}(D)$ are sums of $K$ entries, we have
\begin{align}
S_\pi(D)-S_{\mathrm{id}}(D)
&=
\bigl(S_\pi(D^\star)-S_{\mathrm{id}}(D^\star)\bigr)
+\bigl(S_\pi(D)-S_\pi(D^\star)\bigr)
-\bigl(S_{\mathrm{id}}(D)-S_{\mathrm{id}}(D^\star)\bigr) \nonumber\\
&\ge
\Delta_\pi-K\varepsilon_D-K\varepsilon_D \nonumber\\
&=
\Delta_\pi-2K\varepsilon_D.
\end{align}
Because $\Delta_\pi\ge \Delta_{\min}$, the assumption $\Delta_{\min}>2K\varepsilon_D$ implies
\begin{equation}
S_\pi(D)-S_{\mathrm{id}}(D)>0
\qquad
\forall \pi\neq\mathrm{id}.
\end{equation}
Therefore the identity permutation remains the unique minimizer of $L(D)$.
\end{proof}

Theorem~\ref{thm:app-finite-disambiguity} is the detailed version of the main-text statement. If the correct group matching is separated from the best incorrect one by a sufficiently large margin, then moderate perturbations of the group-cost matrix cannot change the group-level matching result. If this margin becomes small, the correspondence becomes fragile.

\subsection{Perturbation of GCOT Teacher Geometric Embeddings}
We now move from group correspondence to the teacher geometric embeddings used during training. The key idea is simple: a teacher embedding is a weighted average of geometric samples, so it changes only when the transport weights change.

Let
\begin{equation}
T^\star=\sum_{k=1}^K\sum_{\ell=1}^K \Gamma_{k\ell}^\star Q^{\star(k,\ell)}
\end{equation}
be the ideal assembled transport plan. We measure the total transport error by
\begin{equation}
\varepsilon_{\mathrm{gcot}}
:=
\|\Gamma-\Gamma^\star\|_1
+
\sum_{k=1}^K\sum_{\ell=1}^K
\Gamma_{k\ell}^\star
\bigl\|Q^{(k,\ell)}-Q^{\star(k,\ell)}\bigr\|_1.
\end{equation}
The first term measures how much mass is sent to wrong groups. The second term measures how much the sample-level transport differs inside a matched group pair.

For the teacher embeddings, we use the row-normalized transport weights. Let $\bar T$ and $\bar T^\star$ denote the row-normalized versions of $T$ and $T^\star$, respectively, and define
\begin{equation}
\tilde{\mathbf{g}}_i = \sum_{j=1}^{N} \bar T_{ij}\bar{\mathbf{g}}_j,
\qquad
\tilde{\mathbf{g}}_i^\star = \sum_{j=1}^{N} \bar T_{ij}^\star\bar{\mathbf{g}}_j.
\end{equation}

\begin{theorem}[Perturbation of GCOT teacher geometric embeddings]
\label{thm:app-target-perturbation}
Assume that $\|\bar{\mathbf{g}}_j\|_2\le R_g$ for all geometric training samples. Then
\begin{equation}
\frac{1}{N}\sum_{i=1}^{N} \|\tilde{\mathbf{g}}_i-\tilde{\mathbf{g}}_i^\star\|_2
\le
R_g \|T-T^\star\|_1
\le
R_g\,\varepsilon_{\mathrm{gcot}}.
\end{equation}
Moreover, for every sample $i$,
\begin{equation}
\|\tilde{\mathbf{g}}_i-\tilde{\mathbf{g}}_i^\star\|_2
\le
N R_g\,\varepsilon_{\mathrm{gcot}}.
\end{equation}
\end{theorem}

\begin{proof}
We first show that every row sum of $T$ equals $1/N$. By construction,
\begin{equation}
\sum_{j=1}^{N} Q_{ij}^{(k,\ell)} = p_i^{(k)},
\qquad
\sum_{\ell=1}^{K} \Gamma_{k\ell}=\alpha_k.
\end{equation}
Therefore,
\begin{align}
\sum_{j=1}^{N} T_{ij}
&=
\sum_{k=1}^{K}\sum_{\ell=1}^{K}
\Gamma_{k\ell}
\sum_{j=1}^{N} Q_{ij}^{(k,\ell)} \nonumber\\
&=
\sum_{k=1}^{K}\sum_{\ell=1}^{K}\Gamma_{k\ell}p_i^{(k)}
=
\sum_{k=1}^{K}p_i^{(k)}\alpha_k \nonumber\\
&=
\sum_{k=1}^{K}
\frac{A_{ik}^t}{\sum_{i'}A_{i'k}^t}
\cdot
\frac{1}{N}\sum_{i'}A_{i'k}^t
=
\frac{1}{N}\sum_{k=1}^{K}A_{ik}^t
=
\frac{1}{N},
\end{align}
since each row of $A^t$ sums to one. The same argument gives the column sum $1/N$. Hence $\bar T=NT$ and $\bar T^\star=NT^\star$.

Using the teacher embedding definition,
\begin{equation}
\tilde{\mathbf{g}}_i-\tilde{\mathbf{g}}_i^\star
=
\sum_{j=1}^{N}(\bar T_{ij}-\bar T_{ij}^\star)\bar{\mathbf{g}}_j
=
N\sum_{j=1}^{N}(T_{ij}-T_{ij}^\star)\bar{\mathbf{g}}_j.
\end{equation}
By the triangle inequality and the bound $\|\bar{\mathbf{g}}_j\|_2\le R_g$,
\begin{equation}
\|\tilde{\mathbf{g}}_i-\tilde{\mathbf{g}}_i^\star\|_2
\le
NR_g\sum_{j=1}^{N}|T_{ij}-T_{ij}^\star|
=
NR_g\|T_{i:}-T_{i:}^\star\|_1.
\end{equation}
This implies the pointwise bound
\begin{equation}
\|\tilde{\mathbf{g}}_i-\tilde{\mathbf{g}}_i^\star\|_2
\le
NR_g\|T-T^\star\|_1.
\end{equation}
Averaging over $i$ gives
\begin{equation}
\frac{1}{N}\sum_{i=1}^{N}\|\tilde{\mathbf{g}}_i-\tilde{\mathbf{g}}_i^\star\|_2
\le
R_g\|T-T^\star\|_1.
\end{equation}

It remains to bound $\|T-T^\star\|_1$. By direct expansion,
\begin{equation}
T-T^\star
=
\sum_{k,\ell}(\Gamma_{k\ell}-\Gamma_{k\ell}^\star)Q^{(k,\ell)}
+
\sum_{k,\ell}\Gamma_{k\ell}^\star\bigl(Q^{(k,\ell)}-Q^{\star(k,\ell)}\bigr).
\end{equation}
Taking the entrywise $\ell_1$ norm and using $\|Q^{(k,\ell)}\|_1=1$ for every transport plan gives
\begin{equation}
\|T-T^\star\|_1
\le
\|\Gamma-\Gamma^\star\|_1
+
\sum_{k,\ell}\Gamma_{k\ell}^\star\bigl\|Q^{(k,\ell)}-Q^{\star(k,\ell)}\bigr\|_1
=
\varepsilon_{\mathrm{gcot}}.
\end{equation}
Combining the bounds proves the theorem.
\end{proof}

Theorem~\ref{thm:app-target-perturbation} shows that teacher geometric embeddings do not change arbitrarily. Their change is proportional to the amount of misplaced transport mass. This is exactly why the transport error $\varepsilon_{\mathrm{gcot}}$ appears in the main-text prediction bound.

\subsection{Prediction Perturbation and Failure Mode}
We finally connect teacher embedding errors to prediction errors. The next proposition says that the final prediction error has two sources: the mapping network may fail to match the teacher embedding, and the teacher embedding itself may already be perturbed by transport errors.

\begin{proposition}[Prediction perturbation under GCOT-guided mapping]
\label{prop:app-prediction-perturbation}
Assume that the regression head $h$ is $L_h$-Lipschitz on the relevant subset of $\mathbb{R}^{d_a}$. Then, for any sample,
\begin{equation}
|\hat{\bar y}_i-\bar y_i|
\le
L_h\|\hat{\mathbf{g}}_i-\tilde{\mathbf{g}}_i\|_2
+
L_h\|\tilde{\mathbf{g}}_i-\tilde{\mathbf{g}}_i^\star\|_2
+
|h(\tilde{\mathbf{g}}_i^\star)-\bar y_i|.
\end{equation}
If the ideal teacher geometric embedding is sufficient for normalized relaxed adsorption energy prediction, that is, if $h(\tilde{\mathbf{g}}_i^\star)=\bar y_i$, then
\begin{equation}
|\hat{\bar y}_i-\bar y_i|
\le
L_h\|\hat{\mathbf{g}}_i-\tilde{\mathbf{g}}_i\|_2
+
L_h N R_g\,\varepsilon_{\mathrm{gcot}}.
\end{equation}
\end{proposition}

\begin{proof}
By the triangle inequality,
\begin{equation}
|\hat{\bar y}_i-\bar y_i|
\le
|\hat{\bar y}_i-h(\tilde{\mathbf{g}}_i^\star)|
+
|h(\tilde{\mathbf{g}}_i^\star)-\bar y_i|.
\end{equation}
Using $\hat{\bar y}_i=h(\hat{\mathbf{g}}_i)$ and inserting the intermediate target $\tilde{\mathbf{g}}_i$ gives
\begin{align}
|\hat{\bar y}_i-h(\tilde{\mathbf{g}}_i^\star)|
&=
|h(\hat{\mathbf{g}}_i)-h(\tilde{\mathbf{g}}_i^\star)| \nonumber\\
&\le
|h(\hat{\mathbf{g}}_i)-h(\tilde{\mathbf{g}}_i)|
+
|h(\tilde{\mathbf{g}}_i)-h(\tilde{\mathbf{g}}_i^\star)| \nonumber\\
&\le
L_h\|\hat{\mathbf{g}}_i-\tilde{\mathbf{g}}_i\|_2
+
L_h\|\tilde{\mathbf{g}}_i-\tilde{\mathbf{g}}_i^\star\|_2,
\end{align}
where the last step uses the Lipschitz continuity of $h$. This proves the first inequality. If $h(\tilde{\mathbf{g}}_i^\star)=\bar y_i$, then the residual term vanishes. Theorem~\ref{thm:app-target-perturbation} then gives
\begin{equation}
\|\tilde{\mathbf{g}}_i-\tilde{\mathbf{g}}_i^\star\|_2
\le
NR_g\,\varepsilon_{\mathrm{gcot}},
\end{equation}
which proves the second inequality.
\end{proof}

This proposition matches the main text directly. The first term is the mapping error controlled by $\mathcal{L}_{\mathrm{map}}$. The second term is the error that already exists in the teacher geometric embedding because the transport plan is not ideal.

The last result describes the failure mode of the group correspondence stage.

\begin{lemma}[Ambiguous group geometry]
\label{lem:app-uninformative-geometry}
If $\Delta_\pi=0$ for some $\pi\neq\mathrm{id}$, then the identity group correspondence and the correspondence represented by $\pi$ have the same cost under $D^\star$. If $\Delta_\pi<0$ for some $\pi\neq\mathrm{id}$, then the identity correspondence is not optimal. In particular, if
\begin{equation}
\Delta_{k\ell}=
D^\star_{k\ell}+D^\star_{\ell k}-D^\star_{kk}-D^\star_{\ell\ell}\le 0
\end{equation}
for some pair $(k,\ell)$, then this pair of groups cannot be cleanly separated by the group-level matching step.
\end{lemma}

\begin{proof}
By definition,
\begin{equation}
\langle P_\pi,D^\star\rangle-\langle P^\star,D^\star\rangle
=
\sum_{k=1}^{K}D^\star_{k,\pi(k)}-\sum_{k=1}^{K}D^\star_{kk}
=
\Delta_\pi.
\end{equation}
If $\Delta_\pi=0$, the two correspondences have the same cost, so the identity correspondence is not unique. If $\Delta_\pi<0$, then $P_\pi$ has smaller cost, so the identity correspondence is not optimal. The special case of a pairwise swap follows by choosing $\pi$ to swap $k$ and $\ell$.
\end{proof}

Lemma~\ref{lem:app-uninformative-geometry} explains the failure mode in simple terms. If several group matchings have nearly the same cost, the group-level correspondence becomes ambiguous. Then transport mass is more likely to spread across incompatible groups, and the resulting teacher geometric embeddings become less informative.


\section{Experimental protocol}
\label{experiment}
\label{dataset}

\subsection{Open Catalyst Project}

\label{ocp}

The Open Catalyst Project provides large-scale density functional theory (DFT) calculations for adsorbate--catalyst systems and has become a standard benchmark for machine learning studies in heterogeneous catalysis. The OC20 dataset includes more than 1.2 million DFT structural relaxations over 55 elements and 82 adsorbates, with broad coverage of nitrogen-, carbon-, and oxygen-containing adsorbates on inorganic catalyst surfaces. Because DFT relaxation usually requires many costly iterative calculations, OC20 offers a useful testbed for surrogate models that predict adsorption energies and enable high-throughput catalyst screening.

In this work, we focus on the Initial Structure to Relaxed Energy (IS2RE) task in OC20. Given an unrelaxed initial adsorption structure, the goal is to predict the final relaxed adsorption energy without carrying out DFT relaxation. This setting matches the motivation of our study, as it tests whether relaxed adsorption energies can be inferred from information available before the expensive relaxation step. OC20 IS2RE therefore serves as a natural benchmark for relaxation-free adsorption energy prediction.
\begin{table}[tb]
\centering
\captionsetup{skip=10pt}
\caption{\textit{Statistics of training subsets from the Open Catalyst dataset.}}
\label{tab:train_freq_summary}
\begin{tabular}{lcccc}
\toprule
Split & Unique Configurations & Adsorbates & Bulk Materials & Miller Indices \\
\midrule
Train 10k  & 10,000  & 68 & 4,654 & 49 \\
Train 100k & 100,000 & 68 & 8,289 & 49 \\
Train 460k & 460,000& 68 & 8,478 & 49 \\
\bottomrule
\end{tabular}
\end{table}

We evaluate the model on the publicly available OC20 IS2RE datasets under three training settings: Train-10k, Train-100k, and the full-scale setting. These settings allow us to examine model behavior in both low-data and large-scale regimes. Generalization is measured on the four official validation splits. The $\mathbf{ID}$ split contains adsorbates and catalysts seen during training but uses new geometries. The $\mathbf{OOD}_{\mathrm{ads}}$ split contains unseen adsorbates on known catalysts, while the $\mathbf{OOD}_{\mathrm{cat}}$ split contains known adsorbates on unseen catalyst compositions. The $\mathbf{OOD}_{\mathrm{both}}$ split contains both unseen adsorbates and unseen catalyst materials. For evaluation, we randomly sample 2,500 unique configurations from each validation split and combine them into a $\mathbf{Total}$ set of 10,000 configurations, which reports predictive accuracy across these distribution shifts.
\begin{table}[tb]
\centering
\captionsetup{skip=10pt}
\caption{\textit{Statistics of validation splits and the concatenated Val Total set.}}
\label{tab:val_freq_summary}
\begin{tabular}{lcccc}
\toprule
Split & Unique Configurations & Adsorbates & Bulk Materials & Miller Indices \\
\midrule
Val ID              & 2,500 & 68 & 1,839 & 38 \\
Val OOD$_{\text{ads}}$  & 2,500 & 7  & 1,827 & 44 \\
Val OOD$_{\text{cat}}$  & 2,500 & 68 & 750   & 36 \\
Val OOD$_{\text{both}}$ & 2,500 & 7  & 837   & 40 \\
Val Total           & 10,000 & 75 & 3,994 & 49 \\
\bottomrule
\end{tabular}
\end{table}


\subsection{Open Catalyst 2020 Dense adsorption configuration dataset}
Beyond energy prediction on OC20 IS2RE, we also evaluate high-throughput adsorption configuration screening on OC20Dense. Unlike standard IS2RE, where each adsorption structure is treated as an independent regression example, OC20Dense provides multiple candidate adsorption configurations for the same adsorbate--catalyst system. In this benchmark, candidate configurations are ranked by predicted relaxed adsorption energy, and the lowest-energy configuration selected by the model is compared with the DFT global minimum. This setting tests whether a model can identify the most stable adsorption configuration from a dense candidate pool, a central requirement in practical catalyst screening. OC20Dense complements the OC20 IS2RE regression benchmark by moving the evaluation from sample-level energy prediction to system-level configuration selection. It also measures ranking quality and the energy penalty caused by selecting a suboptimal adsorption configuration. Together, these benchmarks assess whether relaxation-free adsorption energy predictors can support both accurate energy estimation and efficient high-throughput configuration screening.

The raw OC20Dense data used in this work contains 973 adsorbate--catalyst systems and 65,073 candidate configurations with DFT relaxed adsorption energies. For our high-throughput screening experiment, we evaluate a 500-system subset with 4,821 selected candidate configurations. Each system keeps up to 10 configurations, always including the DFT global minimum and sampling additional candidates from the system-specific dense candidate pool.

\begin{table}[tb]
\centering
\caption{Statistics of the OC20Dense data used for high-throughput adsorption configuration screening.}
\label{tab:oc20dense_dataset_stats}
\begin{tabular}{lcc}
\toprule
Statistic & Raw OC20Dense & 500-system benchmark \\
\midrule
Adsorbate--catalyst systems & 973 & 500 \\
Candidate configurations evaluated & 65,073 & 4,821 \\
Full candidate pool size & 65,073 & 32,252 \\
Unique adsorbates & 74 & 73 \\
Unique catalyst MPIDs & 833 & 463 \\
Unique Miller indices & 35 & 30 \\
Median candidates per system & 62 & 10 selected / 62 full pool \\
Mean candidates per system & 66.88 & 9.64 selected / 64.50 full pool \\
Maximum candidates per system & 286 & 10 selected / 227 full pool \\
\bottomrule
\end{tabular}
\end{table}

\begin{table}[tb]
\centering
\caption{Energy diversity of the 500-system OC20Dense screening benchmark. Energy span is the difference between the highest- and lowest-energy selected configurations within each system.}
\label{tab:oc20dense_energy_stats}
\begin{tabular}{lcccccc}
\toprule
Statistic & Min & P25 & Median & Mean & P75 & Max \\
\midrule
Selected configs/system & 2 & 10 & 10 & 9.64 & 10 & 10 \\
Full-pool configs/system & 2 & 33 & 62 & 64.50 & 90.25 & 227 \\
Selected energy span (eV) & 0.001 & 0.633 & 1.132 & 1.336 & 1.748 & 6.036 \\
Selected DFT energy (eV) & -6.485 & -2.829 & -1.557 & -1.336 & -0.105 & 8.203 \\
\bottomrule
\end{tabular}
\end{table}


\subsection{Metrics}
\label{metrics}

\paragraph{OC20 relaxed energy prediction.}
We treat OC20 as a sample-wise regression problem. MAE and RMSE summarize average error magnitude and dispersion, while SR@$\delta$ measures how often the absolute error falls within a practical tolerance. In the main tables, we instantiate the thresholded variants with $\delta \in \{0.05, 0.10, 0.20\}$ eV.

Let $e_i = \hat{y}_i - y_i$ denote the prediction error for sample $i$.

\begin{table}[h]\tiny
    \centering
\caption{Metrics for OC20 relaxed energy prediction.}
\label{tab:oc20_metrics_definitions}
\setlength{\tabcolsep}{2pt}
\renewcommand{\arraystretch}{1.45}
\begin{tabular}{p{0.20\linewidth} p{0.20\linewidth} p{0.20\linewidth}}
\toprule
Metric & Definition & Interpretation \\
\midrule
MAE &
$\displaystyle \frac{1}{N}\sum_{i=1}^{N}|e_i|$ &
Average absolute error \\
RMSE &
$\displaystyle \sqrt{\frac{1}{N}\sum_{i=1}^{N}e_i^2}$ &
Error dispersion; penalizes large errors \\
SR@$\delta$ &
$\displaystyle \frac{1}{N}\sum_{i=1}^{N}\mathbb{I}\!\left(|e_i|\le\delta\right)$ &
Success rate within tolerance \\
\bottomrule
\end{tabular}
\end{table}

\begin{table}[h]\tiny
    \centering
\caption{Metrics for OC20Dense high-throughput adsorption configuration screening.}
\label{tab:oc20dense_metrics_definitions}
\setlength{\tabcolsep}{5pt}
\renewcommand{\arraystretch}{1.45}
\begin{tabular}{p{0.20\linewidth} p{0.20\linewidth} p{0.20\linewidth}}
\toprule
Metric & Definition & Interpretation \\
\midrule
Exact &
$\displaystyle
\frac{1}{|\mathcal{S}|}
\sum_{s\in\mathcal{S}}
\mathbb{I}(\hat{c}_s = c_s^*)$ &
Selects the DFT global minimum \\
Within-$\delta$ &
$\displaystyle
\frac{1}{|\mathcal{S}|}
\sum_{s\in\mathcal{S}}
\mathbb{I}\!\left(\Delta_s \le \delta\right)$ &
Selects a configuration within $\delta$ eV of optimum \\
Top-$k$ &
$\displaystyle
\frac{1}{|\mathcal{S}|}
\sum_{s\in\mathcal{S}}
\mathbb{I}\!\left(r_s(\hat{c}_s)\le k\right)$ &
Selected configuration lies in DFT top-$k$ \\
Mean Gap &
$\displaystyle
\frac{1}{|\mathcal{S}|}
\sum_{s\in\mathcal{S}}\Delta_s$ &
Average energy penalty \\
Median Gap &
$\displaystyle
\operatorname{median}\!\left(\{\Delta_s\}_{s\in\mathcal{S}}\right)$ &
Robust energy penalty \\
Inference time &
$\displaystyle t_{\mathrm{inf}}$ &
Wall-clock forward-pass time \\
Forward samples/s &
$\displaystyle \frac{N_{\mathrm{cfg}}}{t_{\mathrm{inf}}}$ &
Inference throughput \\
\bottomrule
\end{tabular}
\end{table}

\paragraph{OC20Dense high-throughput screening.}
For each adsorbate-catalyst system, the model ranks candidate configurations and selects the one with the global minimum predicted energy. Exact checks whether this selected configuration is the DFT optimum; Within-$\delta$ allows a small energy penalty; Top-$k$ asks whether the selected configuration lies among the DFT top-$k$ candidates; Mean Gap and Median Gap quantify the energy penalty of a miss. We report Inference time to characterize latency and Forward samples/s as its throughput counterpart. The same template covers the thresholded and top-$k$ variants used in the tables, including Within-0.05/0.10 eV, Top-2/3, and the corresponding SR@$\delta$ variants.

For system $s \in \mathcal{S}$ with candidate set $\mathcal{C}_s$, the model-selected configuration and the DFT optimum are
\[
\hat{c}_s = \arg\min_{c\in\mathcal{C}_s}\hat{E}_{s,c},
\qquad
c_s^* = \arg\min_{c\in\mathcal{C}_s}E^{\mathrm{DFT}}_{s,c}.
\]
Let $r_s(\hat{c}_s)$ denote the DFT rank of the model-selected configuration, and let
$\Delta_s = E^{\mathrm{DFT}}_{s,\hat{c}_s} - E^{\mathrm{DFT}}_{s,c_s^*}$.

\subsection{Parameter Settings}
\label{baseline}

Our model uses a CatBERTa-initialized RoBERTa encoder, a frozen EquiformerV2 geometric
teacher, GCOT teacher targets, and a text-to-geometry mapper for energy prediction.
Target energies are standardized using the mean and standard deviation of the training
split. For baselines, we use official implementations, released checkpoints, or official
recommended settings whenever available. When the reproduced setting is close to the
official setting, we report the reproduced value; when the difference is substantial, we
report the official full setting used for comparison.

\begin{table}[H]
\tiny
    \centering
\captionsetup{font=small,skip=4pt}
\caption{Core training settings. Batch size denotes per-GPU batch size unless otherwise specified.}
\label{tab:core_parameter_summary}
\renewcommand{\arraystretch}{0.90}
\begin{tabular*}{0.90\textwidth}{@{\extracolsep{\fill}} l l l c c c c c @{}}
\toprule
\toprule
{\scriptsize Model} & {\scriptsize Input} & {\scriptsize Main encoder} & {\scriptsize Batch} & {\scriptsize Optimizer} & {\scriptsize Learning rate} & {\scriptsize Epochs / steps} & {\scriptsize Loss} \\
\midrule
{\em GOAT} & Text + frozen teacher & CatBERTa + mapper & 16 & AdamW & $2\times10^{-5}$ & 8--12 & MAE + map loss \\
CatBERTa & Text & RoBERTa/CatBERTa & 16 & gLLRD & $1\times10^{-6}$ & 60 & MAE \\
GAP & Text + graph & RoBERTa + GAP projector & 32 & AdamW & $1\times10^{-5}$ & 50 & MSE \\
Graphormer & Graph & Graphormer & 128$\times$8 acc. & Adam & $2\times10^{-4}$ & 1M steps / 300 & MAE \\
AdsMT & Text + graph & eSCN + cross-modal attention & 8 & AdamW & $8\times10^{-4}$ & 120 & MAE \\
CGCNN & Graph & Crystal graph CNN & 16 & AdamW & $1\times10^{-3}$ & 20 & MAE \\
SchNet & Graph & Continuous-filter GNN & 64 & AdamW & $1\times10^{-3}$ & 30 & MAE \\
DimeNet++ & Graph & Directional message passing & 4 & AdamW & $1\times10^{-4}$ & 20 & MAE \\
EquiformerV2 & Graph & Equivariant transformer & 6 & AdamW & $1\times10^{-4}$ & 12 & MAE \\
\bottomrule
\bottomrule
\end{tabular*}
\end{table}

\begin{table}[H]
\tiny
    \centering
\captionsetup{font=small,skip=4pt}
\caption{Detailed hyperparameters of {\em GOAT}. We use one unified setting in the appendix for clarity; the loss weights are varied only within the listed range for the larger-scale runs.}
\label{tab:GOAT_hparams}
\renewcommand{\arraystretch}{0.90}
\begin{tabular*}{0.65\textwidth}{@{\extracolsep{\fill}} l c @{}}
\toprule
\toprule
{\scriptsize Hyperparameter} & {\scriptsize {\em GOAT}} \\
\midrule
Text encoder & CatBERTa-initialized RoBERTa \\
Text layers / hidden size / heads & 12 / 768 / 12 \\
Maximum token length & 512 \\
Text pooling & Masked mean pooling \\
Geometry supervision & Frozen EquiformerV2 teacher + GCOT targets \\
GCOT groups ($K$) & 9 \\
GCOT anchor samples & 2048 \\
GCOT alignment dimension & 256 \\
GCOT cluster / sample coefficient & 0.2 / 0.1 \\
Soft clustering epochs / LR / entropy & 200 / $1\times10^{-2}$ / 0.01 \\
Teacher extension top-$k$ & 32 \\
Mapper hidden dimension / layers & 512 / 3 \\
Mapper dropout & 0.0 \\
Energy head & Regressor1 \\
Batch size & 16 \\
Evaluation batch size & 160 \\
Initial learning rate & $2\times10^{-5}$ \\
Optimizer / weight decay & AdamW / 0.01 \\
Mapping loss & MSE + cosine \\
Mapping loss weight & 1.0--1.5 \\
Energy loss / weight & MAE / 1.0 \\
Mixed precision & AMP enabled \\
Random seed & 42 \\
Max epochs & 8--12 \\
\bottomrule
\bottomrule
\end{tabular*}
\end{table}

\begin{table}[H]
\tiny
    \centering
\captionsetup{font=small,skip=4pt}
\caption{Frozen EquiformerV2 teacher used in {\em GOAT}. This encoder is used only during teacher-target construction and is removed at inference time.}
\label{tab:GOAT_teacher_hparams}
\renewcommand{\arraystretch}{0.90}
\begin{tabular*}{0.65\textwidth}{@{\extracolsep{\fill}} l c @{}}
\toprule
\toprule
{\scriptsize Hyperparameter} & {\scriptsize Frozen teacher} \\
\midrule
Number of layers & 8 \\
Sphere channels & 128 \\
Attention hidden channels & 64 \\
Attention heads / value channels & 8 / 16 \\
FFN hidden channels & 128 \\
Maximum degree ($l_{\max}$) & 4 \\
Maximum order ($m_{\max}$) & 2 \\
Grid resolution & 18 \\
Sphere samples & 128 \\
Distance basis functions & 512 \\
Cutoff distance & 12.0 \AA \\
Maximum neighbors & 20 \\
Checkpoint & EquiformerV2 31M pretrained checkpoint \\
\bottomrule
\bottomrule
\end{tabular*}
\end{table}

\begin{table}[H]
\tiny
    \centering
\captionsetup{font=small,skip=4pt}
\caption{Detailed hyperparameters of CatBERTa.}
\label{tab:catberta_hparams}
\renewcommand{\arraystretch}{0.90}
\begin{tabular*}{0.65\textwidth}{@{\extracolsep{\fill}} l c @{}}
\toprule
\toprule
{\scriptsize Hyperparameter} & {\scriptsize CatBERTa} \\
\midrule
Backbone & RoBERTa/CatBERTa \\
Hidden layers / hidden size / heads & 12 / 768 / 12 \\
Maximum positional embeddings & 512 \\
Model head & Pooler \\
Batch size & 16 \\
Optimizer & gLLRD \\
Initial learning rate & $1\times10^{-6}$ \\
Learning rate scheduler & Linear \\
Warmup steps & 0 \\
Early stopping threshold & 20 \\
Max epochs & 60 \\
Loss function & MAE \\
\bottomrule
\bottomrule
\end{tabular*}
\end{table}

\begin{table}[H]
\tiny
    \centering
\captionsetup{font=small,skip=4pt}
\caption{Detailed hyperparameters of GAP.}
\label{tab:gap_hparams}
\renewcommand{\arraystretch}{0.90}
\begin{tabular*}{0.65\textwidth}{@{\extracolsep{\fill}} l c c @{}}
\toprule
\toprule
{\scriptsize Hyperparameter} & {\scriptsize Pre-training} & {\scriptsize Fine-tuning} \\
\midrule
Text backbone & RoBERTa/CatBERTa & RoBERTa/CatBERTa \\
Hidden layers / hidden size / heads & 12 / 768 / 12 & 12 / 768 / 12 \\
Projection dimension & 6272 & 6272 \\
Projection dropout & 0.1 & 0.1 \\
Temperature & 1.0 & N/A \\
Head & CLIP projection & Pooler \\
Batch size & 32 & 32 \\
Optimizer & AdamW & AdamW \\
Initial learning rate & $1\times10^{-5}$ & $1\times10^{-5}$ \\
Weight decay & 0.01 & 0.01 \\
Scheduler & ReduceLR & ReduceLR \\
Patience & 3 & 3 \\
Warmup steps & 0 & 0 \\
Early stop threshold & 5 & 6 \\
Max epochs & 20 & 30 \\
Loss function & CLIP contrastive & MSE \\
\bottomrule
\bottomrule
\end{tabular*}
\end{table}

\begin{table}[H]
\tiny
    \centering
\captionsetup{font=small,skip=4pt}
\caption{Detailed hyperparameters of Graphormer using the official full setting. To reproduce the original 8-GPU global batch on one NVIDIA A40 GPU, we use gradient accumulation with physical batch size 128 and 8 accumulation steps.}
\label{tab:graphormer_hparams}
\renewcommand{\arraystretch}{0.90}
\begin{tabular*}{0.65\textwidth}{@{\extracolsep{\fill}} l c @{}}
\toprule
\toprule
{\scriptsize Hyperparameter} & {\scriptsize Graphormer} \\
\midrule
Number of hidden layers & 12 \\
Hidden dimension $d$ & 768 \\
FFN inner-layer dimension & 768 \\
Attention heads & 32 \\
Hidden dimension per head & 24 \\
FFN dropout / attention dropout & 0.1 / 0.1 \\
Embedding dropout & 0.0 \\
Batch size per GPU & 128 \\
Gradient accumulation steps & 8 \\
Peak learning rate & $2\times10^{-4}$ \\
Warmup steps & 60K \\
Learning rate decay & Linear \\
Adam $\epsilon$ & $1\times10^{-8}$ \\
Adam $(\beta_1,\beta_2)$ & (0.9, 0.999) \\
Gradient clip norm & 5.0 \\
Weight decay & 0.0 \\
Max steps & 1M \\
Max epochs & 300 \\
\bottomrule
\bottomrule
\end{tabular*}
\vspace{6pt}
\small
\begin{minipage}{0.80\textwidth}
\textit{Note}: To reproduce the original 8-GPU setting on a single NVIDIA A40 GPU, we use gradient accumulation with a physical batch size of 128 and 8 accumulation steps, yielding an equivalent global batch size of 1024.
\end{minipage}
\end{table}

\begin{table}[H]
\tiny
    \centering
\captionsetup{font=small,skip=4pt}
\caption{Detailed hyperparameters of AdsMT.}
\label{tab:adsmt_hparams}
\renewcommand{\arraystretch}{0.90}
\begin{tabular*}{0.65\textwidth}{@{\extracolsep{\fill}} l c @{}}
\toprule
\toprule
{\scriptsize Hyperparameter} & {\scriptsize AdsMT} \\
\midrule
Graph encoder & eSCN \\
Number of layers & 4 \\
Sphere channels / hidden channels & 128 / 128 \\
Maximum degree / order & $l_{\max}=4$, $m_{\max}=2$ \\
Cutoff distance & 12.0 \AA \\
Maximum neighbors & 20 \\
Cross-modal embedding dimension & 128 \\
Cross-modal attention heads & 4 \\
Batch size & 8 \\
Initial learning rate & $8\times10^{-4}$ \\
Optimizer & AdamW \\
Scheduler & ReduceLROnPlateau \\
Max epochs & 120 \\
Loss function & MAE \\
\bottomrule
\bottomrule
\end{tabular*}
\end{table}

\begin{table}[H]
\tiny
    \centering
\captionsetup{font=small,skip=4pt}
\caption{Detailed hyperparameters of CGCNN and SchNet.}
\label{tab:cgcnn_schnet_hparams}
\renewcommand{\arraystretch}{0.90}
\begin{tabular*}{0.65\textwidth}{@{\extracolsep{\fill}} l c c @{}}
\toprule
\toprule
{\scriptsize Hyperparameter} & {\scriptsize CGCNN} & {\scriptsize SchNet} \\
\midrule
Atom / hidden channels & 384 & 384 \\
Graph / interaction layers & 6 & 4 \\
FC layers / FC size & 4 / 512 & N/A \\
Filters & N/A & 128 \\
Gaussian smearing functions & 100 & 100 \\
Cutoff distance & 6.0 \AA & 6.0 \AA \\
Aggregation & N/A & Add \\
Batch size & 16 & 64 \\
Initial learning rate & $1\times10^{-3}$ & $1\times10^{-3}$ \\
LR gamma & 0.1 & 0.1 \\
LR milestones & [5, 9, 13] & [10, 15, 20] \\
Warmup epochs / factor & 3 / 0.2 & 3 / 0.2 \\
Max epochs & 20 & 30 \\
Loss function & MAE & MAE \\
\bottomrule
\bottomrule
\end{tabular*}
\end{table}

\begin{table}[H]
\tiny
    \centering
\captionsetup{font=small,skip=4pt}
\caption{Detailed hyperparameters of DimeNet++ and the standalone EquiformerV2 baseline.}
\label{tab:dpp_eqv2_hparams}
\renewcommand{\arraystretch}{0.90}
\begin{tabular*}{0.65\textwidth}{@{\extracolsep{\fill}} l c c @{}}
\toprule
\toprule
{\scriptsize Hyperparameter} & {\scriptsize DimeNet++} & {\scriptsize EquiformerV2 baseline} \\
\midrule
Number of layers / blocks & 3 interaction blocks & 12 \\
Hidden / sphere channels & 256 & 128 \\
Attention hidden channels & N/A & 64 \\
Attention heads / value channels & N/A & 8 / 16 \\
FFN hidden channels & N/A & 128 \\
Radial basis / spherical harmonics & 6 / 7 & N/A \\
Maximum degree / order & N/A & $l_{\max}=6$, $m_{\max}=2$ \\
Grid resolution / sphere samples & N/A & 18 / 128 \\
Output embedding / output layers & 192 / 3 & N/A \\
Residual layers before / after skip & 1 / 2 & N/A \\
Cutoff distance & 6.0 \AA & 12.0 \AA \\
Maximum neighbors & N/A & 20 \\
Batch size & 4 & 6 \\
Initial learning rate & $1\times10^{-4}$ & $1\times10^{-4}$ \\
Optimizer & AdamW & AdamW \\
Weight decay & 0.0 & 0.001 \\
Scheduler & Multi-step & LambdaLR (cosine) \\
LR gamma / milestones & 0.1 / [4, 8, 12] & N/A \\
Warmup epochs / factor & 2 / 0.2 & 0.1 / 0.2 \\
Max epochs & 20 & 12 \\
Loss function & MAE & MAE \\
\bottomrule
\bottomrule
\end{tabular*}
\end{table}



\section{Supplemental Results}
\subsection{Additional RMSE and SR Results on the 460k Regime}
\label{app:rmse_460k}
In the main text, Section 4.1 reports RMSE and SR for the 10k and 100k regimes, while the full-scale 460k comparison is deferred here for completeness. This supplemental table is consistent with the trend already visible in \cref{fig:visualization_appendix}: at the largest training scale, {\em GOAT} remains strongest on the ID and OOD$_{\text{cat}}$ splits, whereas structure-heavy or multimodal baselines obtain lower total RMSE and stronger performance on the OOD$_{\text{ads}}$ and OOD$_{\text{both}}$ splits.

More specifically, AdsMT achieves the best Total RMSE and the best OOD$_{\text{both}}$ RMSE, EquiformerV2 yields the best OOD$_{\text{ads}}$ RMSE, and Graphormer attains the highest SR. By contrast, {\em GOAT} preserves the best ID and OOD$_{\text{cat}}$ RMSE. These results clarify that the advantage of GCOT-guided semantic prediction becomes more localized at full scale: it remains competitive for in-domain and catalyst-shifted cases, while geometric and multimodal baselines benefit more from large-scale training under stronger adsorbate-related distribution shift.

\begin{table}[th]
\centering
\caption{Supplementary RMSE and Success Rate results for energy prediction on the 460k training regime. SR is defined as the percentage of samples with an absolute energy error within $\pm0.1$ eV relative to DFT calculations. The best results are \textbf{bold}.}
\label{tab:rmse_460k}
\setlength{\tabcolsep}{10pt}
    \small
    \begin{tabular}{ll ccccc c}
    \toprule
    \multicolumn{2}{c}{} & \multicolumn{5}{c}{\textbf{RMSE [eV] $\downarrow$}} & \textbf{SR (\%) $\uparrow$} \\
    \cmidrule(lr){3-7} \cmidrule(lr){8-8}
    Data Size & Model & Total & ID & OOD$_{\text{ads}}$ & OOD$_{\text{cat}}$ & OOD$_{\text{both}}$ & Total \\
    \midrule
    460k & Graphormer & 0.893$_{\pm0.007}$ & 0.930$_{\pm0.005}$ & 0.950$_{\pm0.010}$ & 0.910$_{\pm0.008}$ & 0.876$_{\pm0.006}$ & \textbf{15.6$_{\pm0.7}$} \\
    460k & CatBERTa & 1.153$_{\pm0.014}$ & 1.074$_{\pm0.010}$ & 1.336$_{\pm0.008}$ & 1.059$_{\pm0.012}$ & 1.225$_{\pm0.011}$ & 10.1$_{\pm0.5}$ \\
    460k & GAP & 1.021$_{\pm0.015}$ & 0.957$_{\pm0.011}$ & 1.162$_{\pm0.014}$ & 0.974$_{\pm0.013}$ & 1.055$_{\pm0.011}$ & 12.7$_{\pm0.5}$ \\
    460k & AdsMT & \textbf{0.871$_{\pm0.007}$} & 0.774$_{\pm0.012}$ & 1.045$_{\pm0.005}$ & 0.861$_{\pm0.009}$ & \textbf{0.842$_{\pm0.007}$} & 14.1$_{\pm0.4}$ \\
    460k & CGCNN & 0.989$_{\pm0.011}$ & 1.002$_{\pm0.005}$ & 1.077$_{\pm0.011}$ & 0.986$_{\pm0.009}$ & 0.935$_{\pm0.010}$ & 12.2$_{\pm0.5}$ \\
    460k & DimeNet++ & 0.973$_{\pm0.007}$ & 0.950$_{\pm0.006}$ & 1.041$_{\pm0.009}$ & 0.951$_{\pm0.006}$ & 0.969$_{\pm0.006}$ & 14.4$_{\pm0.5}$ \\
    460k & EquiformerV2 & 0.875$_{\pm0.008}$ & 0.744$_{\pm0.004}$ & \textbf{0.920$_{\pm0.009}$} & 0.841$_{\pm0.009}$ & 0.882$_{\pm0.006}$ & 14.0$_{\pm0.5}$ \\
    \rowcolor[gray]{0.9} 460k & {\em GOAT} & 0.968$_{\pm0.008}$ & \textbf{0.742$_{\pm0.008}$} & 1.132$_{\pm0.009}$ & \textbf{0.836$_{\pm0.0044}$} & 1.049$_{\pm0.010}$ & 13.8$_{\pm0.2}$ \\
    \bottomrule
    \end{tabular}
\end{table}
\FloatBarrier

\subsection{Additional Split-wise MAE Across Training Scales}
\label{app:mae_by_scale}

\begin{figure}[h]
    \centering
    \includegraphics[width=1.0\textwidth]{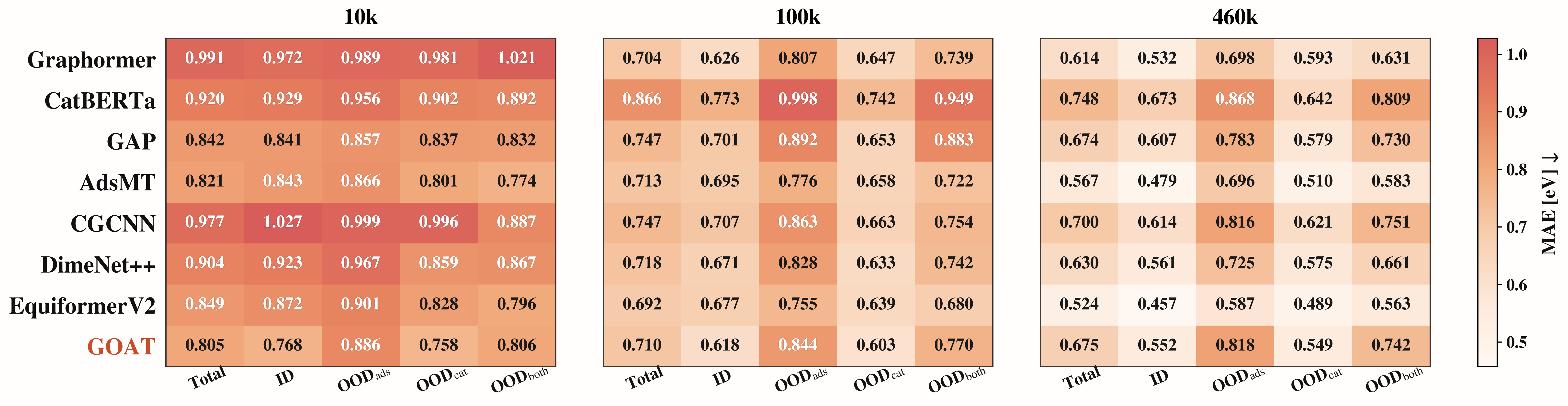}
    \caption{Split-wise MAE [eV] for OC20 IS2RE across the 10k, 100k, and 460k training regimes. Columns correspond to Total, ID, OOD$_{\text{ads}}$, OOD$_{\text{cat}}$, and OOD$_{\text{both}}$; lower values are better. The comparison shows a pronounced low-data advantage for {\em GOAT}, whereas geometry-based models gain more from larger training scales, especially on adsorbate-related distribution shifts.}
    \vspace{0.4cm}
    \label{fig:visualization_appendix}
\end{figure}

\Cref{fig:visualization_appendix} reports split-wise MAE across the 10k, 100k, and 460k training regimes. {\em GOAT} shows a clear advantage in the low-data setting: at 10k, it achieves the lowest MAE on Total (0.805 eV), ID (0.768 eV), and OOD$_{\text{cat}}$ (0.758 eV), while remaining competitive on the other splits. At 100k, it further obtains the best ID (0.618 eV) and OOD$_{\text{cat}}$ (0.603 eV) MAE and remains close to the best Total result. These results demonstrate that GCOT-guided semantic prediction provides accurate and data-efficient energy estimation.

As the training scale increases, structure-centric models benefit more from abundant geometric supervision, while {\em GOAT} remains robust on in-domain and catalyst-shifted cases. This trend is further supported by \cref{tab:rmse_460k}, where {\em GOAT} achieves the best full-scale RMSE on ID and OOD$_{\text{cat}}$. Overall, the results show that {\em GOAT} combines particularly strong low-data accuracy with reliable generalization across important evaluation settings.

\FloatBarrier

\subsection{Additional Inference Efficiency Comparison}
\label{app:cost_detail}

We further report the detailed latency--accuracy comparison on 1000 samples for models trained on the 10k regime. This table complements the visual comparison in main text Section 4.1 figure 3(c) by providing the exact numbers behind the efficiency discussion in the main text.

As shown in \cref{tab:cost_detail}, {\em GOAT} provides the best overall accuracy--efficiency trade-off among the listed methods. Although CGCNN is the fastest model in raw wall-clock time, its MAE is clearly worse than that of {\em GOAT}. Compared with CatBERTa, {\em GOAT} is both faster and more accurate, reducing inference time from 9.33 s to 6.79 s while lowering MAE from 0.920 to 0.805. Compared with DimeNet++ and EquiformerV2, {\em GOAT} is substantially faster while also achieving lower error. In particular, relative to EquiformerV2, {\em GOAT} is more than 12$\times$ faster and simultaneously more accurate. These results support the claim that GCOT-guided semantic prediction preserves the deployment efficiency of text-based inference while retaining strong predictive performance.

\begin{table}[tb]
\centering
\caption{Supplementary inference-time and MAE comparison across various models trained on the 10k dataset and evaluated on 1000 samples. The best results are \textbf{bold}.}
\label{tab:cost_detail}
\footnotesize
\begin{tabular}{lcc}
\toprule
Model & Inference Time [s] & MAE [eV] \\
\midrule
CatBERTa                & 9.33$_{\pm0.232}$  & 0.920$_{\pm0.009}$ \\
CGCNN                   & \textbf{2.01$_{\pm0.412}$} & 0.977$_{\pm0.012}$ \\
DimeNet++               & 17.49$_{\pm4.452}$ & 0.904$_{\pm0.010}$ \\
EquiformerV2            & 83.96$_{\pm8.784}$ & 0.849$_{\pm0.011}$ \\
\rowcolor[gray]{0.9} {\em GOAT} & 6.79$_{\pm0.028}$ & \textbf{0.805$_{\pm0.018}$} \\
\bottomrule
\end{tabular}
\end{table}

\subsection{Additional Qualitative Visualization of Configuration Ranking}
\label{app:visualization_detail}

\paragraph{Supplementary visualization of configuration ranking.}
To complement the quantitative screening metrics, we provide two representative qualitative case studies here. Each row corresponds to one adsorbate--catalyst system. On the left, we visualize the top-5 candidate adsorption configurations under the DFT ground-truth ordering. On the right, we report the ranks predicted by different models for the same candidates. Since the predicted rank is computed among all candidate configurations within the corresponding system, some predicted values can be larger than 5 even though only the DFT top-5 configurations are displayed here.

The top example shows that {\em GOAT} recovers the first three configurations exactly and remains close on the remaining candidates, indicating that the semantic predictor preserves the fine-grained ordering around the optimum. GAP is also competitive, but it swaps the first two candidates. By contrast, EquiformerV2 and Graphormer introduce larger deviations, especially on the best-ranked structure, which is pushed far away from the optimum.

The bottom example is more challenging because several configurations are energetically close and structurally similar. Even in this case, {\em GOAT} still identifies the best two candidates exactly and keeps the rank error small for the remaining ones. These qualitative examples are consistent with the screening results in the main text and further show that {\em GOAT} better preserves the local ordering of promising adsorption configurations.

\paragraph{Rank-error heatmaps on additional screening systems.}
To examine whether the models preserve the ordering of all candidate configurations rather than only recover the lowest-energy one, \cref{fig:densecross} reports signed rank errors on four randomly sampled OC20Dense systems. For configuration $c$ in system $s$, we define the rank error as $\Delta r_{s,c}=\hat r_{s,c}-r^{\mathrm{DFT}}_{s,c}$, where both ranks are computed within the same candidate pool. A positive error means that the model ranks a configuration as less favorable than DFT does, whereas a negative error means that it ranks the configuration as too favorable. The color intensity encodes $|\Delta r_{s,c}|$ and therefore measures the magnitude of the ordering error independently of its direction.

Across the 40 {\em GOAT} entries displayed in the heatmaps, 17 match the DFT rank exactly and all remaining deviations are within four rank positions. In contrast, several baselines exhibit larger local inversions, with errors of six to nine positions for individual configurations. The consistently lighter {\em GOAT} row across all four systems shows that its advantage is not limited to selecting the global minimum: it also preserves the relative order among competing low-energy configurations. As these systems are randomly sampled qualitative cases, this analysis complements rather than replaces the aggregate screening metrics in the main paper.

\begin{figure}[h]
    \centering
    \vspace{-0.2cm}    \includegraphics[width=1.0\textwidth]{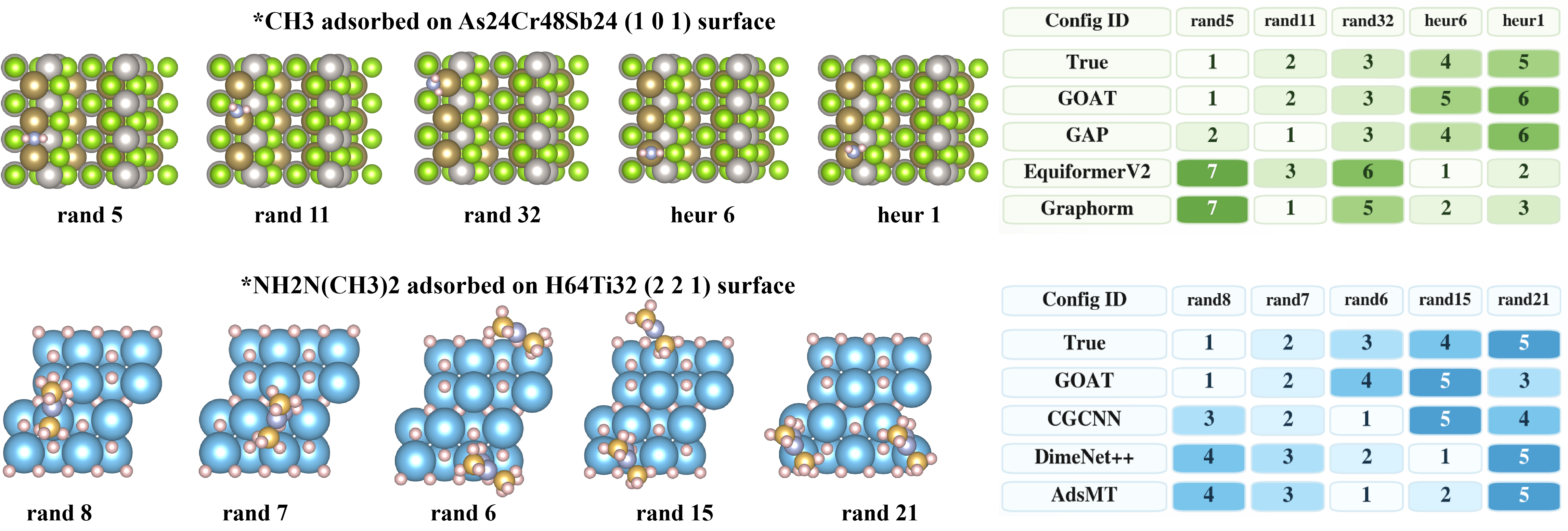}
    \caption{Supplementary qualitative visualization of configuration ranking on two sampled adsorbate--catalyst systems. In each row, the left side shows the DFT top-5 candidate adsorption configurations, and the right side reports the predicted ranks assigned by different models to the same candidates. Smaller rank values indicate better screening performance. }
    \vspace{-0.3cm}
    \label{fig:visualization_appendix2}
\end{figure}
\FloatBarrier
\begin{figure}[h] 
    \centering
    \includegraphics[width=1.0\textwidth]{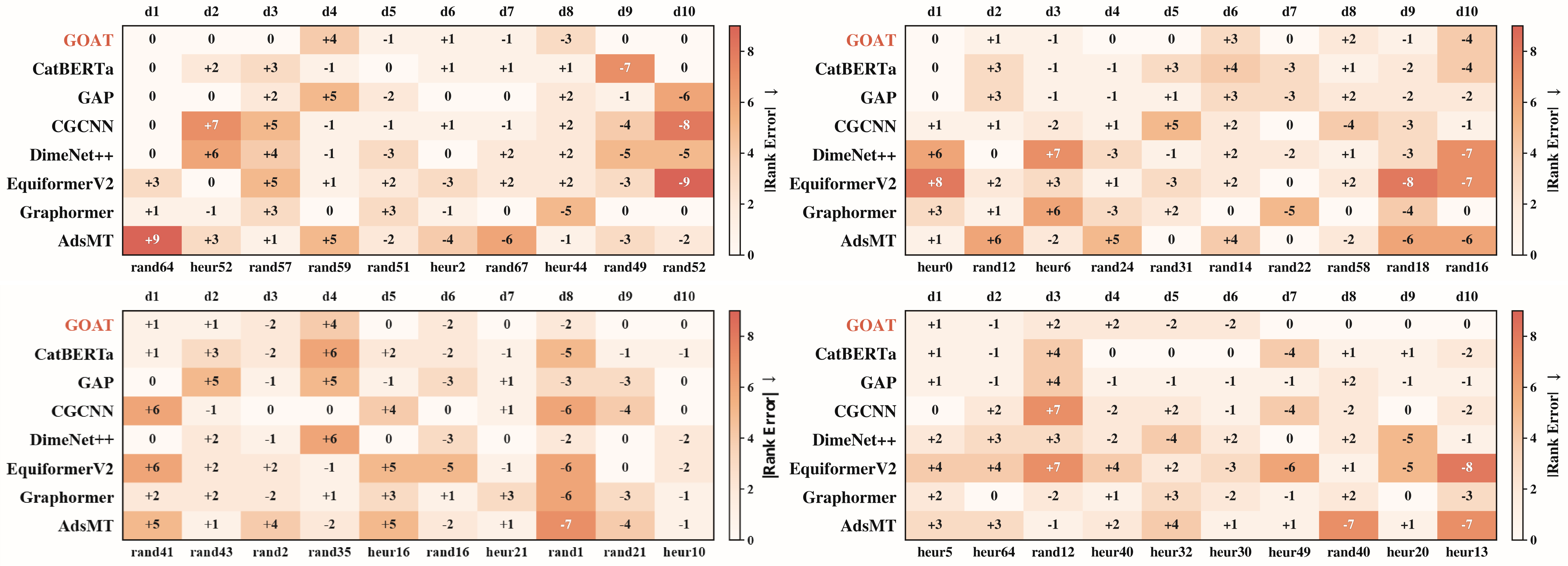}
    \caption{Rank-error heatmaps for different models under the high-throughput screening setting on the same adsorbate-catalyst pair across multiple configurations. Each cell shows the signed difference between the predicted adsorption-energy rank and the true rank, while lighter colors indicate smaller absolute rank errors and darker colors indicate larger deviations.
    }
    \vspace{0cm}
    \label{fig:densecross}
\end{figure}
\FloatBarrier

\section{Background Knowledge in Catalytic Adsorption Energy Prediction} \label{app}

\paragraph{Heterogeneous catalysis.}
Heterogeneous catalysis refers to catalytic reactions in which the catalyst and the reactants are in different phases. In most cases, gas- or liquid-phase reactants interact with a solid catalyst. The elementary steps take place mainly on the catalyst surface and involve diffusion of reactants, adsorption at active sites, surface reactions, and desorption of products. Because the surface is directly involved in bond breaking and bond formation, catalytic behavior depends strongly on the structure, composition, and local atomic environment of the exposed surface.

\paragraph{Catalyst surfaces and surface facets.}
A solid catalyst is often described by a periodic crystalline bulk structure. A catalytic surface can be constructed by exposing a particular facet of the bulk crystal, usually specified by a Miller index such as (111), (100), or (110). Different facets of the same material may expose different atomic arrangements and coordination environments. As a result, the same adsorbate can bind with different strengths on different facets. Both the catalyst composition and the exposed surface facet are therefore important for adsorption energy prediction.

\paragraph{Adsorbates and adsorption configurations.}
An adsorbate is an atom, molecule, or reaction intermediate bound to a catalyst surface. An adsorption configuration describes how the adsorbate is placed on the surface, including the adsorbate identity, adsorption site, molecular orientation, and local arrangement of nearby surface atoms. Common adsorption sites include top, bridge, and hollow sites. A top site usually corresponds to binding with one surface atom, a bridge site with two neighboring surface atoms, and a hollow site with three or more surface atoms. For a given adsorbate--catalyst pair, several candidate configurations may be possible, and their energies can differ substantially.

\paragraph{Adsorption energy.}
Adsorption energy measures the energy change associated with binding an adsorbate to a catalyst surface. It is commonly defined as
\[
\Delta E_{\mathrm{ads}} = E_{\mathrm{total}} - E_{\mathrm{surface}} - E_{\mathrm{adsorbate}},
\]
where $E_{\mathrm{total}}$ is the total energy of the adsorbate--surface system, $E_{\mathrm{surface}}$ is the energy of the clean catalyst surface, and $E_{\mathrm{adsorbate}}$ is the energy of the isolated adsorbate. A more negative adsorption energy generally indicates stronger adsorbate--surface binding. Adsorption energy is a central quantity in computational catalysis because it describes the thermodynamic stability of surface intermediates and is closely related to catalytic activity.

\paragraph{Relaxed adsorption energy.}
In atomistic simulations, the initial adsorption structure is often optimized before the final energy is evaluated. During relaxation, the adsorbate and nearby surface atoms may move to reduce the total energy of the system. Relaxed adsorption energy is the adsorption energy computed after this structural relaxation. It is usually more physically meaningful than the energy of the initial, unrelaxed configuration because it corresponds to a locally stable structure on the potential energy surface. Predicting relaxed adsorption energy from an initial configuration is therefore an important task in adsorption energy prediction.

\paragraph{Local chemical environment.}
Adsorption energy is strongly influenced by the local chemical environment around the adsorbate. Important local factors include the adsorbate type, the surface atoms directly interacting with the adsorbate, the adsorption site, coordination numbers, neighboring atoms, and local bond geometry. Even when two systems have the same adsorbate and catalyst composition, differences in their local environments can lead to different adsorption strengths. This locality is consistent with the principle of electronic nearsightedness, which states that local electronic properties are mainly determined by the nearby atomic environment.

\paragraph{Geometric representation and physical symmetries.}
Adsorption systems are often represented by atomic identities and three-dimensional coordinates. Such geometric representations encode interatomic distances, bond directions, angles, and local coordination patterns, all of which are relevant to adsorption energy. Since adsorption energy is a scalar physical quantity, it should not depend on the absolute position or global orientation of the system. Physically consistent models should therefore satisfy translation invariance and rotation invariance:
\[
f(G + t) = f(G), \quad f(RG) = f(G),
\]
where $G$ denotes the adsorption structure, $t$ is a global translation vector, and $R$ is a global rotation. Some geometric models further use rotation-equivariant internal representations,
\[
h(RG) = D(R)h(G),
\]
which preserve directional information while still producing rotation-invariant energy predictions.

\paragraph{Descriptor-based representation.}
Adsorption systems can also be represented using structured descriptors rather than full three-dimensional structures. These descriptors may include the adsorbate identity, catalyst composition, surface facet, adsorption site, local bonding motif, and neighboring atoms around the adsorption site. Descriptor-based representations are compact and computationally efficient, which makes them useful for large-scale adsorption energy prediction. However, they may omit geometric details that are important for binding. Effective adsorption descriptors should therefore capture the local chemical information most relevant to the adsorbate--surface interaction.
\section{Core Implementation}
\label{app:code}
\makeatletter
\definecolor{mycodegreen}{rgb}{0,0.6,0}
\definecolor{mycodegray}{rgb}{0.2,0.2,0.2}
\definecolor{mycodepurple}{rgb}{0.58,0,0.82}
\definecolor{mybackcolour}{rgb}{0.96,0.96,0.96}
\lstdefinestyle{appendixcode}{
    commentstyle=\color{mycodegreen},
    keywordstyle=\color{magenta},
    numberstyle=\footnotesize\color{mycodegray},
    stringstyle=\color{mycodepurple},
    basicstyle=\ttfamily\footnotesize, 
    breakatwhitespace=false,         
    breaklines=true,                 
    captionpos=t,
    keepspaces=true,                 
    numbers=left,                    
    numbersep=5pt,                  
    showspaces=false,                
    showstringspaces=false,
    showtabs=false,                  
    tabsize=2,
    frame=single,                    
    rulecolor=\color{black},
    xleftmargin=1.95em,  
    xrightmargin=1.95em,  
    language=Python
}
\makeatother

Listing~\ref{lst:gcot_core} shows the core implementation of GCOT. It builds fixed geometry-space teacher embeddings by soft grouping semantic and geometric embeddings, solving sample-level and group-level optimal transport, and applying barycentric projection.

\begin{lstlisting}[style=appendixcode, caption={Core implementation of GCOT teacher construction}, label={lst:gcot_core}]
def _sinkhorn_from_cost(cost, p, q, gamma, maxiter, eps=1e-12):
    # Entropic OT solver on a fixed cost matrix.
    scale = np.mean(cost) + eps
    cost = cost / scale
    K = np.exp(-cost / max(gamma, eps))
    K = np.clip(K, eps, None)

    b = np.ones_like(q)
    a = np.ones_like(p)
    for _ in range(maxiter):
        a = p / np.clip(K @ b, eps, None)
        b = q / np.clip(K.T @ a, eps, None)

    P = (a.reshape(-1, 1) @ b.reshape(1, -1)) * K
    return P, float(np.sum(cost * P))


def _soft_cluster_assignments(x, num_clusters, epochs, lr, temp,
                              entropy_weight, device):
    # Learn soft groups with reconstruction + entropy regularization.
    x_t = torch.from_numpy(x).float().to(device)
    _, dim = x_t.shape
    centers = torch.nn.Parameter(torch.randn(num_clusters, dim, device=device))
    opt = torch.optim.Adam([centers], lr=lr)

    for _ in range(epochs):
        logits = (x_t @ centers.t()) / max(temp, 1e-6)
        weights = torch.softmax(logits, dim=1)
        recon = weights @ centers
        recon_loss = torch.mean((recon - x_t) ** 2)
        entropy = -torch.mean(torch.sum(weights * torch.log(weights + 1e-9), dim=1))
        loss = recon_loss - entropy_weight * entropy

        opt.zero_grad()
        loss.backward()
        opt.step()

    with torch.no_grad():
        logits = (x_t @ centers.t()) / max(temp, 1e-6)
        weights = torch.softmax(logits, dim=1).cpu().numpy()
    return weights.astype(np.float32)


def _build_gcot_teacher_core(self, src_base, tgt_base, args, device):
    # src_base: semantic embeddings; tgt_base: frozen geometric embeddings.
    k = max(1, min(args.hier_num_clusters, src_base.shape[0], tgt_base.shape[0]))

    # Soft grouping in both modalities.
    src_soft = self._soft_cluster_assignments(
        src_base, k, args.hier_soft_epochs, args.hier_soft_lr,
        args.hier_soft_temp, args.hier_soft_entropy, device
    )
    tgt_soft = self._soft_cluster_assignments(
        tgt_base, k, args.hier_soft_epochs, args.hier_soft_lr,
        args.hier_soft_temp, args.hier_soft_entropy, device
    )
    src_weights = src_soft.mean(axis=0).reshape(-1, 1)
    tgt_weights = tgt_soft.mean(axis=0).reshape(-1, 1)

    # Pairwise sample cost.
    src64 = src_base.astype(np.float64, copy=False)
    tgt64 = tgt_base.astype(np.float64, copy=False)
    src_sq = np.sum(src64 * src64, axis=1, keepdims=True, dtype=np.float64)
    tgt_sq = np.sum(tgt64 * tgt64, axis=1, keepdims=True, dtype=np.float64).T
    C_full = np.clip(src_sq + tgt_sq - 2.0 * (src64 @ tgt64.T), 0.0, None)

    pair_cost = np.zeros((k, k), dtype=np.float64)
    pair_plan = [[None for _ in range(k)] for _ in range(k)]

    # Sample-level OT inside each semantic-geometric group pair.
    for i in range(k):
        p = src_soft[:, i].astype(np.float64, copy=False)
        p_sum = p.sum()
        if p_sum <= 0:
            continue
        p = (p / p_sum).reshape(-1, 1)

        for j in range(k):
            q = tgt_soft[:, j].astype(np.float64, copy=False)
            q_sum = q.sum()
            if q_sum <= 0:
                continue
            q = (q / q_sum).reshape(-1, 1)

            Q, cost = self._sinkhorn_from_cost(
                C_full, p, q,
                args.hier_sample_gamma,
                args.hier_sample_maxiter
            )
            pair_plan[i][j] = Q.astype(np.float32, copy=False)
            pair_cost[i, j] = cost

    # Group-level OT over coarse semantic-geometric regimes.
    Gamma, _ = self._sinkhorn_from_cost(
        pair_cost,
        src_weights.astype(np.float64, copy=False),
        tgt_weights.astype(np.float64, copy=False),
        args.hier_cluster_gamma,
        args.hier_cluster_maxiter,
    )

    # Assemble the global transport plan.
    T = np.zeros((src_base.shape[0], tgt_base.shape[0]), dtype=np.float64)
    for i in range(k):
        for j in range(k):
            gamma_ij = Gamma[i, j]
            if gamma_ij <= 0:
                continue
            Q = pair_plan[i][j]
            if Q is None:
                continue
            T += gamma_ij * Q.astype(np.float64, copy=False)

    # Barycentric teacher projection.
    row_sums = T.sum(axis=1, keepdims=True)
    row_sums[row_sums == 0] = 1.0
    aligned_teacher = ((T / row_sums) @ tgt_base).astype(np.float32)
    return aligned_teacher
\end{lstlisting}

Listing~\ref{lst:mapper_core} shows the mapping network used to amortize the GCOT teacher rule into a deployable text-to-geometry predictor.

\begin{lstlisting}[style=appendixcode, caption={Core implementation of the text-to-geometry mapping network}, label={lst:mapper_core}]
class GeoMapper(nn.Module):
    """
    Input: semantic sentence embedding u_i.
    Output: predicted geometry-space embedding g_hat_i.
    """

    def __init__(self, input_dim: int, output_dim: int,
                 hidden_dim: int, num_layers: int, dropout: float = 0.0):
        super().__init__()
        num_layers = max(1, int(num_layers))
        hidden_dim = int(hidden_dim)
        dropout = float(dropout)

        if num_layers == 1:
            self.mapper = nn.Linear(input_dim, output_dim)
        else:
            layers = []
            in_dim = input_dim
            for _ in range(num_layers - 1):
                layers.extend([
                    nn.Linear(in_dim, hidden_dim),
                    nn.LayerNorm(hidden_dim),
                    nn.GELU(),
                ])
                if dropout > 0:
                    layers.append(nn.Dropout(dropout))
                in_dim = hidden_dim
            layers.append(nn.Linear(in_dim, output_dim))
            self.mapper = nn.Sequential(*layers)

        self.mapper.apply(_init_linear_layer)

    def forward(self, x):
        return self.mapper(x)


def _mapping_loss_fn(pred, target, mse_weight, cosine_weight):
    # Match both position and direction in the teacher space.
    mse_loss = torch.nn.functional.mse_loss(pred, target)
    cosine_loss = 1.0 - torch.nn.functional.cosine_similarity(
        pred, target, dim=-1
    ).mean()
    total = float(mse_weight) * mse_loss + float(cosine_weight) * cosine_loss
    return total, mse_loss, cosine_loss
\end{lstlisting}



\end{document}